%% file: neurips_2026.tex
\documentclass{article}

\usepackage[main, final]{neurips_2026}

\usepackage[utf8]{inputenc}
\usepackage[T1]{fontenc}
\usepackage{hyperref}
\usepackage{url}
\usepackage{array}
\usepackage{booktabs}
\usepackage{multirow}
\usepackage{amsfonts}
\usepackage{amsmath}
\usepackage{amssymb}
\usepackage{microtype}
\usepackage{xcolor}
\usepackage{graphicx}
\usepackage{subcaption}
\usepackage{wrapfig}
\usepackage{bm}
\usepackage{algorithm}
\usepackage[noend]{algpseudocode}

\setcitestyle{numbers,square,sort&compress,citesep={,}}

\newcommand{\bel}{\mathbf{b}}
\newcommand{\actset}{\mathcal{A}}
\newcommand{\map}{\mathcal{M}}
\newcommand{\eig}{\mathrm{EIG}}
\newcommand{\Hent}{\mathcal{H}}
\newcommand{\Scal}{\mathcal{S}}
\newcommand{\Gtrav}{G_{\mathrm{trav}}}
\newcommand{\Gsearch}{G_{\mathcal{S}}}
\newcommand{\Gmp}{G_{\mathrm{mp}}}

\newcommand{\quest}{QUEST}
\newcommand{\questSR}{\mbox{QUEST-SR}}
\newcommand{\questMR}{\mbox{QUEST-MR}}
\newcommand{\questHet}{\mbox{QUEST-Het}}
\newcommand{\bcPath}{\mbox{BC-PathEIG}}
\newcommand{\bcGreedy}{\mbox{BC-GreedyEIG}}
\newcommand{\greedyEIG}{\mbox{Greedy-EIG}}
\newcommand{\pathEIG}{\mbox{Path-EIG}}
\newcommand{\greedyNATS}{\mbox{Greedy-NATS-MR}}
\newcommand{\pathNATS}{\mbox{Path-NATS-MR}}
\newcommand{\spMR}{\mbox{Single-policy-as-MR}}
\newcommand{\spHet}{\mbox{Single-policy-as-Het}}
\newcommand{\site}{Gascola}

\title{QUEST: Q-Learning for Uncertainty-Guided\\ Efficient Search Teams}

\author{%
  Arsh Verma \qquad Tejus Gupta \qquad Jeff Schneider\\
  Robotics Institute, Carnegie Mellon University, 
  Pittsburgh, PA 15213\\
  \texttt{\{arshv,tejusg,schneide\}@cs.cmu.edu}\\
}

\begin{document}

\maketitle

\input{sections/00_abstract}
\input{sections/01_introduction}
\input{sections/02_related_work}
\input{sections/03_problem_setup}
\input{sections/04_method}
\input{sections/05_experiments}
\input{sections/06_discussion}

\begin{ack}
This work was supported by the U.S. Army Research Office and the U.S. Army
Futures Command under Contract No.~W911NF-20-D-0002.
\end{ack}

\bibliographystyle{plainnat}
\bibliography{longstrings,refs}

\clearpage
\appendix
\input{sections/A1_appendix}

\end{document}

%% file: sections/00_abstract.tex
\vspace{-3mm}
\begin{abstract}
Robot teams searching large outdoor areas must make online decisions about
where each robot should sense next, with the goal of locating all objects
in as little time as possible. Searching efficiently requires the robots to
spread across different regions and to weigh long-term benefit over
immediate gain, for example clearing a small unsearched area nearby before
departing for a distant part of the map. Each decision commits a robot to a
multi-step route, and poor waypoint choices waste budget: a robot revisits
ground that it or a teammate has already searched, or heads early for a
remote region, spending travel on the way and leaving nearby gaps that cost
a return trip and erode overall coverage. We present \quest{}, a decentralized graph Q-learning framework in which each
robot makes independent, asynchronous decisions based on the shared belief
about the environment, its remaining budget, and information about its
teammates' positions and chosen routes, if available. \quest{} learns the
long-term value of each waypoint choice with graph-attention Q-networks
trained on a standard Bellman objective, and one interface serves single
robots, homogeneous teams, and heterogeneous UAV--UGV teams. In simulation, our results show that its advantage over baselines grows as more robots
contribute to searching the same unsearched ground. With four ground robots
it reaches an F-score of $0.910$, versus $0.875$ for the strongest learned
baseline over $1{,}000$ episodes. This widening lead remains consistent
across three independent training seeds and persists under communication
outages and robot failures never seen in training. We further show that the
same formulation supports a single heterogeneous policy that transfers to
team compositions it never trained on, finding objects earlier with $10\%$ less travel and $12\%$ less redundant coverage. The gains are largest where
map topology, crowding, and a tight budget make these long-term costs
matter.
\end{abstract}

%% file: sections/01_introduction.tex
\section{Introduction}
\label{sec:intro}

Robot teams are increasingly deployed to search areas too large or
dangerous for people to inspect: for survivors and hazards after a
disaster, for wildlife and damaged infrastructure in environmental
surveys, and for sparse targets such as gas leaks in public-safety missions
\citep{tabib2024decentralized,bakshi2023guts,ghods2021nats,popovic2020informative,nigam2008persistent,chung2011search}.
In each case the team must locate the objects as quickly as possible, with each robot deciding where to sense next as evidence arrives, under limits on travel distance and mission time.

\emph{Active search} formalizes this decision problem: an agent adaptively
chooses where to observe, based on its posterior over object locations, so
as to find as many objects as possible within a fixed budget
\citep{garnett2012bayesian,krause2008near,golovin2010near}. Unlike
coverage-based planners, which sweep an area regardless of what is observed, active
search adapts each decision to the evidence gathered so far. We study its
decentralized multi-robot form, in which robots with noisy sensors choose
waypoints or sensing tiles online rather than follow tours fixed before
launch. We model it as shared-belief search on a cell graph
(Fig.~\ref{fig:setup_schematic}): each cell carries a posterior
probability of containing an object, which the robots update through their
observations. In this setting, each choice commits a robot to a
\emph{route} along which it senses and spends path budget, so its value
depends both on the information gathered en route and on where the route
leaves the robot. A route that is informative now can end deep in a dead
end or consume the budget needed to reach the remaining regions. On open maps and
budget-rich settings such mistakes are easily recovered from. However, in constrained
terrain such as forests, road networks, and collapsed buildings, early
route choices determine which regions remain reachable later.

A team can search faster than a single robot. Robots can
partition the search area, avoid repeated effort, and exploit
complementary platforms: UAVs sweep large regions quickly with broad but
noisy sensing, while UGVs make slower, local, high-confidence
observations. These benefits, however, require the robots to act as a
coordinated team rather than as independent searchers. Without
coordination, robots converge on the same promising region, revisit ground
already searched by teammates, or leave difficult regions unresolved, even
though each decision looks reasonable in isolation. This coordination must
also be decentralized and asynchronous, since robots complete their routes
at different times and cannot wait for one another. A good waypoint choice
must therefore account not only for the robot's own future, but also for
the routes its teammates have already chosen.

Existing robotic active-search methods fall short of this requirement in
one or both of two ways: they plan myopically, or they offer limited
support for team coordination. Greedy and path-integral planners score a
route by the information it collects
\citep{ghods2021nats,bakshi2023guts,cast_banerjee2023,cdas_banerjee2026,gupta2025efficient},
and learned policies amortize expert planners through imitation and
inherit their horizon
\citep{igoeefficient,nguyen2024amortized,gupta2025efficient}.
Informative path planners optimize over longer horizons but target a
single robot
\citep{hollinger2014sampling,binney2012branch,popovic2020informative}.
As a result, these approaches do not account for the long-term
consequences of a route for the team.

\begin{figure}[t]
  \centering
  \includegraphics[width=\linewidth]{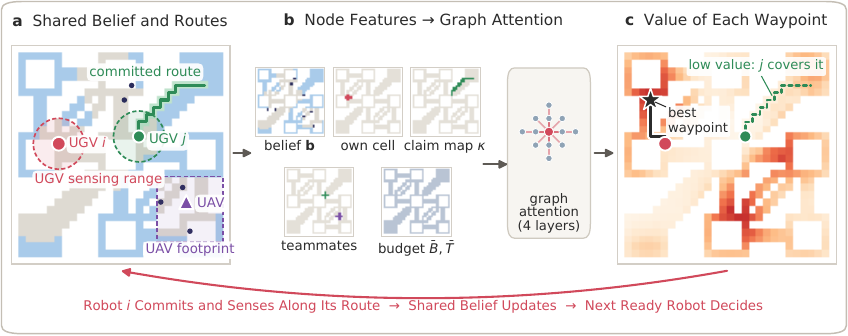}
  \caption{\textbf{\quest{} scores a waypoint by its long-term consequences
  for the team, not just by what the route sees.} (a) Robots share one
  belief over the map (blue roads: not yet searched; grey: searched; dots:
  detected objects). UGV $i$ (red) is ready to choose, while teammate UGV
  $j$ (green) drives its committed route and a UAV (purple) senses a square
  footprint. (b) Robot $i$'s inputs become node features on the cell graph,
  and a graph-attention network scores every feasible waypoint. (c) Darker red
  marks higher value. Waypoints along $j$'s route score low, and $i$ commits
  to finishing the nearby dead-end room ($\star$), which would otherwise
  cost a return trip through its narrow entrance later.}
  \vspace{-5mm}
  \label{fig:intro}
\end{figure}

To capture these consequences, we propose learning the value of the
\emph{post-route state}: the updated belief, together with the robot's
position and remaining budget and its teammates' positions and chosen
routes, at the moment a route ends. We introduce \quest{} (Q-learning for
Uncertainty-guided Efficient Search Teams), a decentralized framework in
which each robot uses a learned estimate of this value to select waypoints
independently and asynchronously, with teammates' chosen routes encoded as
a \emph{claim map} over the cell graph (Fig.~\ref{fig:intro}). Training uses
the standard one-step Bellman target; the novelty lies in the formulation, in which actions are variable-duration routes, robots act asynchronously
over a shared belief, and teammates' routes enter each robot's state, under
one decentralized interface for all platforms.
Because the policy acts locally on graph nodes, the same weights
transfer to new maps and to unseen team compositions.

\textbf{Contributions.} This paper makes four contributions:
\begin{enumerate}\itemsep0pt
\item \textbf{Formulation.} Multi-robot active search cast as
  asynchronous, variable-duration route decisions over a shared belief,
  with one decentralized interface for single robots, homogeneous teams,
  and heterogeneous UAV--UGV teams (\S\ref{sec:setup}).
\item \textbf{Learning post-route value.} A decentralized graph Q-learning
  method that conditions each waypoint's value on teammates' intent
  through a claim map, credits each robot with the reward its route earned
  while teammates kept acting, treats budget exhaustion as truncation
  rather than termination, and uses type-specific value heads for
  heterogeneous teams (\S\ref{sec:method}).
\item \textbf{Gains that grow with team size.} The lead over the strongest
  learned baseline more than doubles from two to four UGVs ($1{,}000$
  episodes per team size), consistently across three training seeds, and
  zeroing the claim map at test time degrades performance increasingly
  with team size; a single robot, in turn, learns to finish a region before
  leaving it (\S\ref{sec:exp_multi}--\S\ref{sec:exp_single}).
\item \textbf{Generalization without retraining.} The same policies
  transfer to unseen heterogeneous team compositions, communication
  outages, robot failures, and a map of a real field site
  (\S\ref{sec:exp_hetero}--\S\ref{sec:exp_site}). All results are in
  simulation.
\end{enumerate}

%% file: sections/02_related_work.tex
\section{Related Work}
\label{sec:related}

\paragraph{Robotic active search.}
Bayesian active search and adaptive sensing choose queries by expected
information gain or submodular surrogates
\citep{garnett2012bayesian,krause2008near,golovin2010near}, and
informative path planning extends this to robots that sense along
trajectories \citep{hollinger2014sampling,binney2012branch,popovic2020informative}.
Multi-robot active search adds realistic noise and decentralized
decisions: NATS and GUTS use Thompson sampling with depth-aware noise
\citep{ghods2021nats,bakshi2023guts}, CAST and CDAS account for travel cost
\citep{cast_banerjee2023,cdas_banerjee2026}, aerial teams have been
fielded \citep{tabib2024decentralized}, and RL has been applied to
multi-agent active search \citep{igoe2021multi}. We keep the
shared-posterior interface of these planners and use them as baselines and
teachers.

\paragraph{Amortized active-search policies.}
The closest prior work amortizes expert planners into neural policies
trained by imitation, often on a graph over the map or the robots
\citep{igoeefficient,nguyen2024amortized,gupta2025efficient,tzes2022graph}.
\quest{} keeps this scalable representation, and the path-integral expert
as a baseline, but learns the value of the post-route state instead of
imitating a route score.

\paragraph{Multi-agent RL and communication.}
In MARL terms, \quest{}'s team policy is parameter-shared independent
Q-learning
\citep{tampuu2017multiagent,de2020independent} with intent-augmented
observations: robots of one type share a Q-network and act on their own
observations, with no centralized critic or value mixer. Centralized
training coordinates through critics, value decomposition,
counterfactual credit, or teacher--student guidance
\citep{lowe2017maddpg,rashid2020monotonic,sunehag2018vdn,foerster2017counterfactual,ctds_zhao2022,ptde_chen2024,magpo_li2026,cadp_zhou2025},
and learned communication optimizes messages, recipients, or schedules
\citep{sukhbaatar2016commnet,foerster2016dial,jiang2018atoc,singh2019ic3net,das2019tarmac,kim2019message_dropout,freed2020discrete_comm,zhu2024communication_survey}.
\quest{} instead broadcasts what search teams already share: the
posterior, teammate positions, and committed routes. Multi-agent
imitation and offline MARL
\citep{magail_song2018,r2bc_mattson2025,omar_pan2022,madiff_zhu2024,b3c_kim2025}
learn from fixed behavior, whereas \quest{} learns online.

\paragraph{Temporal abstraction and air--ground teams.}
Each waypoint is a temporally extended action, as in options and
macro-actions \citep{sutton1999options,bacon2017option,he2010puma}; we
price its duration in the reward and discount per decision
(\S\ref{sec:training}). Multi-robot search systems, including air--ground
teams, often assign explicit roles or hierarchies
\citep{nigam2008persistent,parker2016multiple,chung2011search}. \quest{}
keeps the team flat, with type-specific value heads, and lets the division
of labor be learned.

%% file: sections/03_problem_setup.tex
\section{Problem Setup}
\label{sec:setup}

\begin{wrapfigure}[12]{r}{0.42\linewidth}
  \vspace{-11mm}
  \centering
  \includegraphics[width=\linewidth]{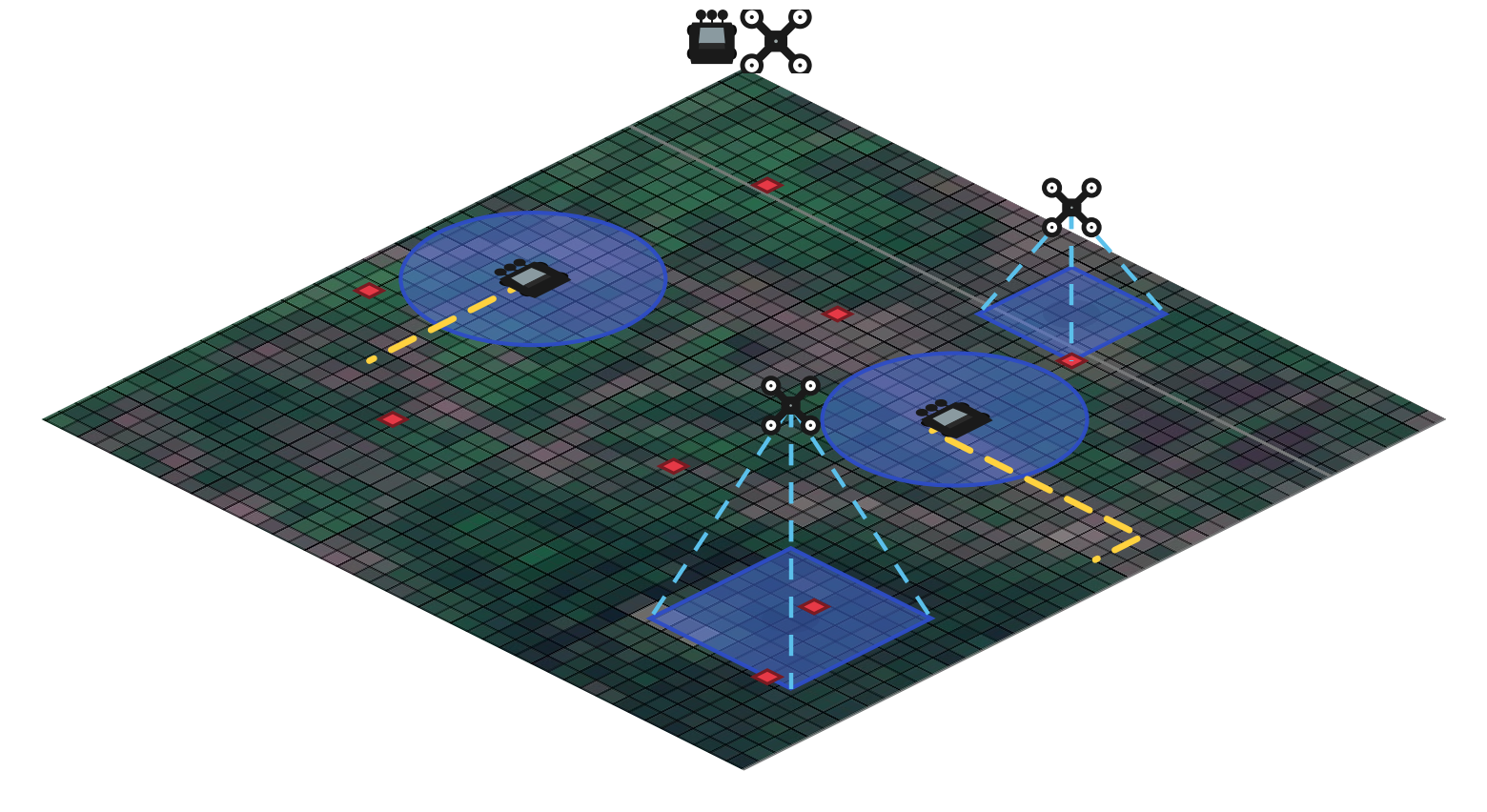}
  \caption{\textbf{Heterogeneous search on a shared grid.} UGVs sense a
  neighborhood of every cell on their routes (yellow); UAVs sense square
  tiles whose size depends on altitude. Red: hidden objects.}
  \label{fig:setup_schematic}
  \vspace{-3mm}
\end{wrapfigure}

\paragraph{Search region and belief.}
The search region is a square occupancy grid $\map$ (for the controlled
maps, $30\times30$ cells of $30$\,m; Fig.~\ref{fig:maps}). The
\emph{searchable cells} $\Scal$ are those some platform can observe,
including cells a UGV cannot enter. Each searchable cell $c$
independently contains an object, $\theta_c\sim\mathrm{Bernoulli}(\rho)$.
All robots share one belief $\bel\in[0,1]^{\Scal}$ of posterior object
probabilities. Observing cell $c$ yields a noisy $o_c\in[0,1]$ whose noise
$\sigma$ depends on platform and range (App.~\ref{appx:env_sensing}),
and $\bel_c$ is updated by exact Bayes' rule. Uncertainty is the total
entropy $\Hent(\bel)=\sum_{c}h(\bel_c)$, with $h$ the Bernoulli entropy.

\paragraph{Platforms.}
A \emph{UGV} chooses a traversable waypoint, drives the shortest path to it on the four-connected travel graph $\Gtrav$ of traversable cells (one
budget unit per cell), and senses every cell within three cells of each
cell it visits, with noise $\sigma\in\{0.05,0.20,0.45\}$ rising with
range. A \emph{UAV} chooses a sensing tile: an $f_k\times f_k$
square with $f_k\in\{2,4,8\}$ at altitude $k\in\{0,1,2\}$ and noise
$\sigma\in\{0.15,0.25,0.35\}$. It flies over obstacles at three cells per
tick, pays Manhattan distance, and senses along its flight. A
close-range UGV observation takes a cell from prior $0.1$ to posterior
$0.9$ in about one observation, while the widest UAV footprint needs about
ten (App.~\ref{appx:sensor_points}).

\paragraph{Teams and budgets.}
We study a single UGV, homogeneous teams of $M$ UGVs, and heterogeneous
teams of $U$ UGVs and $V$ UAVs. Each episode has a path budget $B$ (per
team, or per platform type in heterogeneous teams) and a cap $T$ on the
number of waypoint decisions. An episode ends when a budget or the
decision cap is exhausted, or when the search is \emph{settled}: every
cell for a single robot, and $95\%$ of searchable cells for teams, has
posterior below $0.05$ or above $0.9$.

\paragraph{Decisions and information.}
Robots act at \emph{decision epochs}. At an epoch, a ready robot chooses
an action from its action set $\actset$ (waypoints or tiles), and the
simulator executes the route over several ticks. All robots sense while
moving, and every observation updates the shared belief immediately. The
next epoch occurs when any robot finishes its route, so execution is
event-driven and asynchronous. A ready robot observes the belief $\bel$,
its own position and remaining budget, and each teammate's position and
\emph{committed route} (the part of its chosen route not yet driven), and acts on
this alone, with no central planner. The result is a decentralized
decision process over beliefs whose actions have variable duration
(options, \citealp{sutton1999options}); we index a robot's own decisions
by $n$.

\paragraph{Objective.}
We score the prediction $\hat\theta_c=\mathbf{1}[\bel_c>0.9]$ by its F-score against
$\theta$ and report it against consumed (team) path length, so a curve
that rises sooner means objects found with less travel; tables use fixed
checkpoints on this axis.

%% file: sections/04_method.tex
\section{Method}
\label{sec:method}

\quest{} scores each waypoint by the learned value of its post-route state.
Algorithm~\ref{alg:async} gives the training loop.

\subsection{Graph state and claim map}
\label{sec:gnn}

\paragraph{Node features.}
Every searchable cell $c$ is a node. For a single UGV at cell $p$, a node
holds the belief $\bel_c$, an indicator $\mathbf{1}[c=p]$ of the robot's own
cell, and four budget values: the fractions of the path budget and decision
cap already used ($\beta,\tau$) and the normalized amounts left
($\bar B,\bar T$). Budgets are randomized in training, so the policy must
read them to act well under any budget. Team policies add the number of
teammates at $c$, the number whose current waypoint is $c$, and the claim
$\kappa_c$ defined next (full list in App.~\ref{appx:gnn_details}).

\paragraph{Claim map.}
Teammate positions alone do not reveal where teammates are about to
sense. The claim map therefore marks every cell on a teammate's committed
route,
\begin{equation}
\label{eq:claim_map}
\kappa_c=\mathbf{1}\big[\exists\, j\neq i:\ c \text{ lies on the unexecuted part of robot } j\text{'s route}\big],
\end{equation}
where $i$ is the acting robot; for a UAV teammate the flight path is
projected onto the grid. Each robot thus sees intended coverage, not
just current positions. A binary claim avoids a decay constant tuned to
budget and team size. Claims are advisory: routes are not interrupted, and robots that become ready at
the same tick choose from the same claim map, so simultaneous choices can
still overlap.

\paragraph{Network.}
The policy is a four-layer graph attention network
\citep{velickovic2018gat} (eight heads of width $64$, layer normalization)
on a message-passing graph $\Gmp$ that links each searchable cell to every
searchable cell within Manhattan distance $d_M\le9$ ($7$ for policies with UAVs),
with edge feature $1/(d_M+1)$ (App.~\ref{appx:gnn_details}). A head reads
out one Q-value per action in the platform's action set. The
heterogeneous policy shares the backbone but uses type-specific input
projections and UGV and UAV Q-heads. Because the network is local and
teammate channels are counts, the same weights run on new maps and on team
compositions absent from training.

\subsection{Reward}
\label{sec:reward}

The reward for a route has three parts: the information it gained, the cost
of driving it, and a bonus for resolving the map early. For a single robot,
let $\Delta\Hent_n$ be the entropy reduction along the route chosen at
decision $n$, measured on the realized posterior, and $\ell_n>0$ the route's
length in path-budget units. The reward is
\begin{equation}
\label{eq:reward}
r_n=\underbrace{\Delta\Hent_n\Big(1+\frac{\eta}{\ell_n}\Big)}_{\text{information}}
-\underbrace{c_\ell\,\ell_n\vphantom{\Big(}}_{\text{travel}}
+\underbrace{\Delta\Phi_n\vphantom{\Big(}}_{\text{completion bonus}}
\end{equation}
The $\eta/\ell_n$ factor favors routes that gain more
information per unit of travel, and $c_\ell$ is the cost per unit of travel. Entropy reduction drives cells toward
posterior $0$ or $1$, and the F-score (\S\ref{sec:setup}) counts cells above
$0.9$, so the reward pays for the resolution the metric depends on. A
zero-length action (the current cell, or an unreachable target) receives
$r_n=-c_r$ instead, which keeps the agent from idling.

The bonus tracks a progress score $\Phi_n$, high when many cells are
resolved and little budget is spent:
\begin{equation}
\label{eq:completion}
\Phi_n=R_0\,\max(0,\,2u_n-1)^2\,(1-\beta_n),
\end{equation}
where $u_n$ is the fraction of \emph{resolved} cells ($\bel_c\notin[0.1,0.9]$), a
looser test than the \emph{settled} one that ends the episode
(\S\ref{sec:setup}), and $\beta_n$ the fraction of budget used. Progress is
zero until half the cells are resolved and then grows quadratically (general
form in App.~\ref{appx:reward_details}). The bonus $\Delta\Phi_n$ is the amount
by which $\Phi_n$ exceeds its previous best in the episode, or zero if it does
not. The total bonus is therefore at most $R_0$ and cannot be earned twice by
letting progress fall and recover.

\paragraph{Team reward.}
In a team, teammates act while robot $i$ is still driving, so its reward is
accumulated over time. Call the time between two consecutive decision epochs
an \emph{interval} $e$. In each interval, robot $i$ earns an individual
reward $g^i_e$ and the team earns a shared reward $G_e$:
\begin{equation}
\label{eq:team_parts}
g^i_e=\Delta\Hent^{i}_e-c_\ell\,\ell^{i}_e,\qquad
G_e=\eta\,\frac{\Delta\Hent_e}{\ell_e}+\Delta\Phi_e .
\end{equation}
These are the terms of Eq.~\ref{eq:reward}, split into what robot $i$ did
itself ($\Delta\Hent^i_e$ from its own observations, $\ell^i_e$ its own
travel) and what the team did together ($\Delta\Hent_e$ and $\ell_e$ are team
totals; the $\eta$ term is zero if $\ell_e=0$). A running
reward $A^i$ starts at zero when robot $i$ commits to a route and is updated
after every interval:
\begin{equation}
\label{eq:team_reward}
A^i\leftarrow A^i+g^i_e+\frac{G_e}{M} ,
\end{equation}
where $M$ is the number of robots ($U+V$ in mixed teams), and $r_n$ is the
value of $A^i$ when the route ends. Collisions carry a soft penalty: if UGV $i$
ends the interval on another UGV's cell, $A^i+g^i_e$ is halved before the team
share is added. Robots do not block each other, and UAVs are exempt. For $M=1$ a route spans one interval and this
reduces to Eq.~\ref{eq:reward}.

Because $g^i_e$ uses the true posterior, re-sensing cells a teammate has
resolved earns almost nothing, so robots learn to coordinate from the
observations. In teams a zero-length action earns nothing but uses up a
decision. Coefficients are in App.~\ref{appx:reward_details}.

\subsection{Learning target}
\label{sec:training}

Each completed route is stored as one transition $(s_n,a_n,r_n,s_{n+1},d_n)$,
where $s_{n+1}$ is the robot's observation at its next decision. We use the
one-step Bellman target with Double-DQN action selection
\citep{vanHasseltDoubleDQN2016} and clipped double-Q evaluation
\citep{fujimoto2018td3}. With online networks $q_1,q_2$ and target networks
$q^-_1,q^-_2$, let $q_{\min}=\min(q_1,q_2)$ and
$q^-_{\min}=\min(q^-_1,q^-_2)$. The target is the route's reward plus the
discounted value of the best next waypoint:
\begin{equation}
\label{eq:target}
y_n=r_n+\gamma\,(1-d_n)\,q^-_{\min}\big(s_{n+1},a^\star\big),
\qquad
a^\star=\arg\max_{a\in\actset(s_{n+1})}q_{\min}(s_{n+1},a),
\end{equation}
and both online networks minimize the squared error to $y_n$ over
a mini-batch. Here $d_n=1$ only if the search is settled
(\S\ref{sec:setup}). Exhausting a budget is a \emph{truncation}:
we still bootstrap, so values are not pulled to zero at an arbitrary
horizon. Target networks are Polyak-averaged (rate $0.005$). We discount once per decision ($\gamma=0.95$) and price
route duration in the reward; a semi-Markov target was unstable with
randomized budgets (App.~\ref{appx:smdp}).

\paragraph{Parameter sharing and heterogeneity.}
Robots of one type share a Q-network and a replay buffer and act on their
own observations at test time. In heterogeneous teams, UGV and UAV
transitions from the same asynchronous stream are sampled into per-type
mini-batches, and each head is trained with Eq.~\ref{eq:target} over its
own action set.

\begin{algorithm}[t]
\caption{Asynchronous training of \quest{}}
\label{alg:async}
\small
\begin{algorithmic}[1]
\Require Q-networks $q_1,q_2$ and targets $q^-_1,q^-_2$ (per platform
type); replay buffer $\mathcal{D}$; $W$ parallel workers
\For{each worker, in parallel}
  \State Reset: sample map, objects, team size or composition, and budget
  multipliers \mbox{$\sim\mathrm{Unif}(0.7,1.3)$}
  \Loop
    \State Advance the simulator tick by tick until some robot $i$ is
    ready; all robots sense and update $\bel$
    \State Update every robot's running reward $A^j$ with this interval
    (Eq.~\ref{eq:team_reward})
    \State Build robot $i$'s observation $s$: belief, own state,
    teammates' positions, claim map (Eq.~\ref{eq:claim_map})
    \If{robot $i$ has a pending decision $(s_i,a_i)$}
      \State Add $(s_i,a_i,A^i,s,d)$ to $\mathcal{D}$; reset $A^i\gets0$
    \EndIf
    \State $a\gets\epsilon$-greedy over feasible actions of
    $q_{\min}(s,\cdot)$; commit robot $i$ to the route to $a$
    \State $(s_i,a_i)\gets(s,a)$; \textbf{if} the episode ended
    \textbf{then} flush pending decisions and reset
  \EndLoop
\EndFor
\Statex \textbf{Learner:} after every $256$ new transitions, take gradient
steps on mini-batches from $\mathcal{D}$ (per platform type), sampling
each transition about $10$ times on average; use target
Eq.~\ref{eq:target} and Polyak-update $q^-_1,q^-_2$
\end{algorithmic}
\end{algorithm}

%% file: sections/05_experiments.tex
\section{Experiments}
\label{sec:exp}

We test whether learned post-route value pays off as teams grow
(\S\ref{sec:exp_multi}), for a single robot (\S\ref{sec:exp_single}), in
mixed fleets (\S\ref{sec:exp_hetero}), and under stress
(\S\ref{sec:robustness}--\S\ref{sec:exp_site}).

\subsection{Setup}
\label{sec:exp_setup}

\begin{figure}[t]
  \centering
  \vspace{-2.5mm}
  \includegraphics[width=\linewidth]{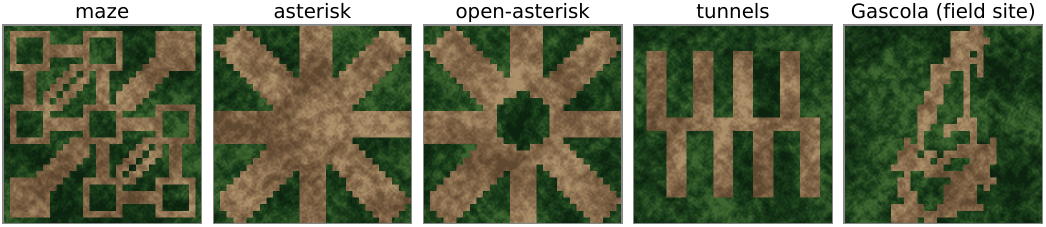}
  \caption{\textbf{The evaluation maps span constrained and open
  topologies.} The rightmost map is digitized from the \site{} field
  site. Brown: traversable by UGVs; searchable cells add a one-cell rim
  that UGVs can see but not enter.}
  \vspace{-4mm}
  \label{fig:maps}
\end{figure}

\paragraph{Maps.}
The four controlled $30\times30$ maps vary topology (Fig.~\ref{fig:maps}).
The \emph{constrained} maps are \texttt{maze}, a $3\times3$ grid of rooms
joined by narrow bridges, and \texttt{tunnels}, a spine with eight dead-end
branches. The \emph{open} controls are \texttt{asterisk}, eight arms
around a wide core, and \texttt{open-asterisk}, whose hollow core joins
the arms through parallel detours. The \site{} map is digitized from the
forested field site of about $75{,}000$\,m$^2$ where we previously
deployed active-search policies on an autonomous ground vehicle
\citep{gupta2025efficient}; only its geometry is used, and the
rest is simulated.

\paragraph{Protocols.}
Every \quest{} policy (\questSR{} for a single UGV, \questMR{} for UGV
teams, \questHet{} for UAV--UGV teams) is trained on \texttt{maze} alone, with object
density $\rho=0.1$ and budgets randomized by $\pm30\%$. Evaluation uses
sparser objects ($\rho=0.03$), which makes the search longer and harder,
and tighter budgets (App.~\ref{appx:protocol}), so every result tests
generalization beyond training.
All methods see identical episodes. The BC baselines were trained on the \site{} map, so they too
transfer zero-shot to every controlled map; the online planners are
recomputed on every map. Single-UGV and UGV-team policies are
trained with three seeds (figures show the first; App.~\ref{appx:seeds}
reports all three); the heterogeneous policy is a single run. Team results
pool $1{,}000$ episodes per team size in $20$ fixed blocks of $50$; the
costly online planners and the stress tests use the first block, so
baseline values there differ slightly (App.~\ref{appx:protocol}). Error
bars and $\pm$ values are one standard error over episodes; $p$-values are
two-sided Welch $t$-tests unless noted.

\paragraph{Baselines.}
All methods share belief updates, action sets, and feasibility masks.
\emph{Random} picks a feasible action uniformly. \greedyEIG{} picks the
action with the highest one-step expected information gain (EIG);
\pathEIG{} accumulates EIG along the shortest path to each endpoint, with
a length penalty \citep{gupta2025efficient}. \greedyNATS{} and \pathNATS{}
are team versions using the NATS score \citep{ghods2021nats}, with each
robot replanning on the shared belief. \bcGreedy{} and \bcPath{} amortize
\greedyEIG{} and \pathEIG{} by imitation \citep{gupta2025efficient}, on
the \quest{} backbone; in teams every robot runs the single-robot BC
policy. \bcPath{} is the strongest learned baseline in every team setting.
\spMR{} and \spHet{} run \questSR{} (and a single-UAV policy for UAVs) on
every robot, with the shared belief but no teammate inputs.

\subsection{Team contention: the lead grows with team size}
\label{sec:exp_multi}

As more robots share a map, their routes compete for the same regions; if
\quest{} values the post-route state, including teammates' routes, its
advantage should grow with the team. We train \questMR{} on \texttt{maze}
with team size drawn from $\{2,3,4\}$ in each episode and evaluate it at
$M=2,3,4$ with a shared team budget of $500$.

\input{figures/fig_multi_robot}

\questMR{} leads \bcPath{} at every team size, and the lead more than
doubles with the team: from $+0.016$ at $M=2$ to $+0.035$ at $M=4$, where
it is positive in all $20$ blocks (Fig.~\ref{fig:multi},
Table~\ref{tab:multi}; paired growth $+0.019\pm0.003$, $p<0.001$). The
baselines lose ground as the team grows, while \questMR{} holds between
$0.910$ and $0.922$. The online planner shows the same pattern: \pathNATS{}
beats \questMR{} with two robots ($0.934$ vs.\ $0.915$ on the first block)
but trails by $0.056$ with four. Mid-mission the lead is larger still:
$+0.050$ at path length $200$ for $M=2$. The growth also holds for every
training seed: the lead over \bcPath{} is
positive at every team size and grows from $M=2$ to $M=4$ by $+0.046$,
$+0.025$, and $+0.030$ (App.~\ref{appx:seeds}).

The policies rely on teammates' routes. Zeroing only the claim-map input at test time, with the same weights and
episodes, costs \questMR{} $0.039$--$0.060$ F-score at every $M=4$
checkpoint ($p<0.001$); at $75\%$ of the budget the cost is larger for
four robots than for two ($+0.045\pm0.016$, $p=0.004$;
App.~\ref{appx:masking}).

\begin{table}[t]
\centering
\small
\setlength{\tabcolsep}{5pt}
\begin{tabular}{@{}lccc@{}}
\toprule
& $M=2$ & $M=3$ & $M=4$ \\
\midrule
\bcPath{} & $0.906$ & $0.889$ & $0.875$ \\
\spMR{} & $0.904$ & $0.876$ & $0.839$ \\
\textbf{\questMR{}} & $\mathbf{0.922}$ & $\mathbf{0.917}$ & $\mathbf{0.910}$ \\
\midrule
Lead over \bcPath{} & $+0.016$ ($19/20$) & $+0.027$ ($20/20$) & $+0.035$ ($20/20$) \\
Lead over \spMR{} & $+0.018$ ($20/20$) & $+0.041$ ($20/20$) & $+0.071$ ($20/20$) \\
\bottomrule
\end{tabular}
\vspace{1mm}
\caption{\textbf{The lead of \questMR{} grows with team size.} F-score at
team path length $500$ on \texttt{maze}, $1{,}000$ episodes per cell
(s.e.\ $\le0.005$; Random and \bcGreedy{} score $0.79$--$0.84$). Leads are
block means; parentheses count the $20$ blocks with a positive lead.}
\vspace{-5mm}
\label{tab:multi}
\end{table}

Policies that ignore teammates' routes send several robots after the
same region, and do so more often as the team grows. \questMR{} reads
teammates' routes, so it holds its F-score. Team size also changes each robot's budget share
and decision rate, so the growth combines contention with these effects.

\subsection{Single robot: where does looking ahead help?}
\label{sec:exp_single}

\bcPath{} already scores information along a whole route, so post-route
value should add to it where a route can leave a region half-searched or
force a return trip through a bottleneck, and should show up as objects
found sooner. We train \questSR{} on \texttt{maze} and evaluate it
zero-shot on the other three maps ($50$ episodes per map, budget $300$).

\input{figures/fig_single_robot}

On the constrained training map, \questSR{} leads \bcPath{} at every
checkpoint for all three training seeds (path length $150$--$300$; $12/12$
cells, $+0.013$ to $+0.034$; App.~\ref{appx:seeds}). On the unseen maps it
finds objects sooner: at path length $150$ it leads for every seed on
\texttt{tunnels} and \texttt{open-asterisk}, and matches \bcPath{} on
\texttt{asterisk}. As the budget runs out, \bcPath{} catches up on the
open maps and finishes ahead on \texttt{tunnels} (Fig.~\ref{fig:single}).

\begin{table}[t]
\centering
\small
\setlength{\tabcolsep}{4pt}
\begin{tabular}{@{}lcccccc@{}}
\toprule
& \multicolumn{3}{c}{Region resolved before exit ($\uparrow$)} & \multicolumn{3}{c}{Re-entries per episode ($\downarrow$)} \\
\cmidrule(lr){2-4}\cmidrule(lr){5-7}
Map & \questSR{} & \bcPath{} & $p$ & \questSR{} & \bcPath{} & $p$ \\
\midrule
\texttt{maze} & $\mathbf{0.843}$ & $0.740$ & $<0.001$ & $\mathbf{2.12}$ & $2.76$ & $<0.001$ \\
\texttt{tunnels} & $\mathbf{0.856}$ & $0.824$ & $0.004$ & $\mathbf{2.80}$ & $4.18$ & $<0.001$ \\
\texttt{asterisk} & $\mathbf{0.858}$ & $0.785$ & $<0.001$ & $2.94$ & $3.24$ & $0.12$ \\
\texttt{open-asterisk} & $\mathbf{0.864}$ & $0.797$ & $<0.001$ & $3.28$ & $\mathbf{2.88}$ & $0.039$ \\
\bottomrule
\end{tabular}
\vspace{1mm}
\caption{\textbf{\questSR{} finishes a region before it leaves.}
\emph{Resolved before exit}: fraction of a region's cells with posterior
$\le0.1$ or $\ge0.9$ when the robot leaves it; regions are fixed graph
communities of each map. \emph{Re-entries}: returns to a region already
left. Means over $50$ episodes per policy and map; bold marks the better
policy at $p<0.05$ (s.e.\ in App.~\ref{appx:trajectory}).}
\vspace{-5mm}
\label{tab:trajectory}
\end{table}

The learned policy also searches differently. On every map, \questSR{} resolves
more of a region before leaving it ($+0.03$ to $+0.10$, all $p\le0.004$;
Table~\ref{tab:trajectory}). This pays where returning is expensive: on the
constrained maps it also re-enters regions less often ($-0.64$ on
\texttt{maze}, $-1.38$ on \texttt{tunnels}), because every return means
crossing a bottleneck again. On the open maps a departed region is cheap to
revisit, so completion buys little.

The lead appears early because, given enough
budget, any competent policy eventually resolves a $30\times30$ map, so
curves converge as the budget runs out. The team and mixed-fleet leads also
peak before the budget ends.

\subsection{Heterogeneous UAV--UGV teams}
\label{sec:exp_hetero}

We next ask whether one policy can combine UAVs and UGVs under a binding
budget, including on team compositions it never trained on. We train
\questHet{} on \texttt{maze} with $(U,V)\in\{1,2\}^2$ ($U$ UGVs,
$V$ UAVs) and evaluate it on all $16$ compositions with $U,V\le4$
(Fig.~\ref{fig:hetero_combined}; $25$ episodes each; budgets $400$ for UGVs
and $1000$ for UAVs). We report
F-score at team path length $500$, about a third of the combined budget,
where most compositions are still budget-limited.

\input{figures/fig_hetero_combined}

On the unseen
teams of one UAV with three or four UGVs, \questHet{} has the highest
F-score at path length $500$ (Fig.~\ref{fig:hetero_composition}); across the eight
compositions with one or two UAVs, it leads or ties \bcPath{} on six
(Fig.~\ref{fig:hetero_gap}). Pooled over one UAV with two to four UGVs, it
reaches $0.759$ versus $0.728$ ($p<0.05$) while travelling $10\%$ less with
$12\%$ less redundant coverage (both $p<0.001$; Table~\ref{tab:coordination}).
Once budgets saturate, \bcPath{} catches up and leads on $14$ of $16$
compositions (App.~\ref{appx:hetero_composition}).

\begin{table}[t]
\centering
\small
\setlength{\tabcolsep}{5pt}
\begin{tabular}{@{}lccc@{}}
\toprule
Method & F-score ($\uparrow$) & Path length ($\downarrow$) & Redundant cells ($\downarrow$) \\
\midrule
Random & $0.676\pm0.011$ & $835\pm14$ & $0.328\pm0.007$ \\
\bcGreedy{} & $0.665\pm0.010$ & $810\pm18$ & $\mathbf{0.253\pm0.005}$ \\
\bcPath{} & $0.728\pm0.010$ & $818\pm13$ & $0.298\pm0.005$ \\
\spHet{} & $0.667\pm0.013$ & $\mathbf{726\pm30}$ & $0.272\pm0.010$ \\
\textbf{\questHet{}} & $\mathbf{0.759\pm0.010}^{*}$ & $734\pm17^{**}$ & $0.261\pm0.009^{**}$ \\
\bottomrule
\end{tabular}
\vspace{1mm}
\caption{\textbf{\questHet{} finds more objects with less travel and less
overlap.} One UAV with two, three, or four UGVs on \texttt{maze}, $75$
episodes per row. F-score at team path length $500$; path length and
redundant cells over the whole episode. Bold: best per column;
$^{*}p<0.05$, $^{**}p<0.001$ versus \bcPath{}.}
\vspace{-5mm}
\label{tab:coordination}
\end{table}

The mixed-fleet gain is coordination while the budget binds, and it
requires team-level structure: \spHet{} travels as little as \questHet{}
but reaches only $0.667$, because it stops early and cannot share the
work.

On two-UGV--one-UAV teams (Table~\ref{tab:roles}), the gain comes from a
learned division of labor: each single-agent policy's UAV favors one
footprint, while \questHet{}'s UAV both screens ($39\%$ of its actions at
the widest footprint) and confirms ($61\%$ at the narrowest). No role is
assigned, yet \questHet{} cuts duplicate coverage by $69\%$ and total path by $31\%$
relative to \bcPath{} (App.~\ref{appx:roles}).

\begin{table}[t]
\centering
\small
\setlength{\tabcolsep}{6pt}
\begin{tabular}{@{}lcccc@{}}
\toprule
Policy & Duplicate coverage ($\downarrow$) & UAV wide & UAV narrow & Total path ($\downarrow$) \\
\midrule
Random & $0.383$ & $6\%$ & $71\%$ & $1227$ \\
\bcGreedy{} & $0.387$ & $60\%$ & $22\%$ & $1097$ \\
\bcPath{} & $0.391$ & $19\%$ & $71\%$ & $1033$ \\
\spHet{} & $0.455$ & $84\%$ & $16\%$ & $1082$ \\
\textbf{\questHet{}} & $\mathbf{0.122}$ & $39\%$ & $61\%$ & $\mathbf{715}$ \\
\bottomrule
\end{tabular}
\vspace{1mm}
\caption{\textbf{\questHet{} learns a division of labor without assigned
roles.} Two UGVs and one UAV on \texttt{maze}, $25$ episodes. UAV wide /
narrow: share of the UAV's actions at the $8\times8$ / $2\times2$
footprint (the rest use $4\times4$). Duplicate coverage: fraction of sensed
cells observed by more than one robot.}
\vspace{-5mm}
\label{tab:roles}
\end{table}

\subsection{Robustness to outages and failures}
\label{sec:robustness}

In the field, links drop and robots break down. We test whether the lead
survives such conditions, absent from training, with the four-UGV team on
the first $50$-episode block of \S\ref{sec:exp_multi}. In an \emph{outage}, three of the four robots stop
sharing observations at a random time in the first $25\%$ of the team
budget, for up to $25\%$ or $50\%$ of the budget; a disconnected robot
senses into a private belief that is merged back on reconnection. In a
\emph{failure}, one or two robots stop permanently at a random time before
a given fraction of the team budget.

\begin{table}[t]
\centering
\small
\setlength{\tabcolsep}{3.2pt}
\begin{tabular}{@{}lcccccccc@{}}
\toprule
& & \multicolumn{2}{c}{Outage (max.\ length)} & \multicolumn{4}{c}{One failure (before budget fraction)} & Two failures \\
\cmidrule(lr){3-4}\cmidrule(lr){5-8}\cmidrule(lr){9-9}
Method & Clean & $25\%$ & $50\%$ & $0.3$ & $0.5$ & $0.6$ & $1.0$ & $1.0$ \\
\midrule
Random & $0.791$ & $0.804$ & $0.804$ & $0.787$ & $0.784$ & $0.798$ & $0.807$ & $0.763$ \\
\bcGreedy{} & $0.815$ & $0.811$ & $0.808$ & $0.819$ & $0.826$ & $0.829$ & $0.823$ & $0.819$ \\
\bcPath{} & $0.853$ & $0.861$ & $0.856$ & $0.862$ & $0.877$ & $0.871$ & $0.869$ & $0.860$ \\
\textbf{\questMR{}} & $\mathbf{0.913}$ & $\mathbf{0.912}$ & $\mathbf{0.890}$ & $\mathbf{0.912}$ & $\mathbf{0.908}$ & $\mathbf{0.915}$ & $\mathbf{0.914}$ & $\mathbf{0.907}$ \\
\midrule
Lead over \bcPath{} & $+0.060$ & $+0.051$ & $+0.034$ & $+0.050$ & $+0.031$ & $+0.044$ & $+0.045$ & $+0.047$ \\
\bottomrule
\end{tabular}
\vspace{1mm}
\caption{\textbf{\questMR{} keeps its lead under outages and failures it
never trained on.} Four UGVs on \texttt{maze}; F-score near the end of the
team budget (path length $500$; $450$--$495$ when failures remove budget,
App.~\ref{appx:robustness_protocols}). $50$ episodes per cell; s.e.\
$\le0.013$. Clean: the first block of
Table~\ref{tab:multi}.}
\vspace{-5mm}
\label{tab:robustness}
\end{table}

\questMR{} leads in every condition (Table~\ref{tab:robustness}): by
$+0.051$ and $+0.034$ under outages and by $+0.031$ to $+0.050$ under
failures. Under failures its F-score stays within $0.907$--$0.915$, the
narrowest range of any method. The longest outage costs it $0.023$ (it alone reads teammates'
routes), yet it still leads by $0.034$. Mixed fleets adapt as well: when a UGV fails, \questHet{}'s UAV
shifts ten points of its actions (Table~\ref{tab:roles}) from wide-area
screening to close-range confirmation, the lost UGV's role (App.~\ref{appx:c3_hetero}).
Across a sweep of outage start and duration, the lead stays positive in
every setting ($+0.027$ to $+0.061$; App.~\ref{appx:c2_results}). Outages
make teammates' routes and beliefs stale and raise \questMR{}'s overlap
between robots, yet under the longest outage it still overlaps less
($0.511$) than \bcPath{} does with full communication ($0.535$); an outage
here delays sharing rather than partitioning the team.

\subsection{Transfer to a field-site map}
\label{sec:exp_site}

The \site{} map is open terrain without rooms or dead-end branches
(Fig.~\ref{fig:maps}), and it is the map the BC baselines were trained on.
Transferred zero-shot from \texttt{maze}, \questMR{} ties \bcPath{} with
four UGVs ($0.937$ vs.\ $0.936$), while \questSR{} and \questHet{} trail by
$0.025$ and $0.034$ (App.~\ref{appx:site}), as the open controlled maps
predict.

%% file: figures/fig_multi_robot.tex
\begin{figure}[t]
  \centering
  \includegraphics[width=\linewidth]{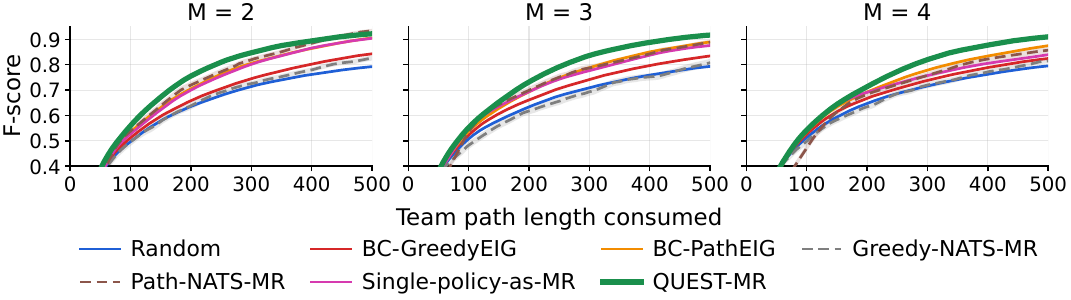}
  \caption{\textbf{As the team grows, baselines lose ground and
  \questMR{} does not.} F-score versus team path length on \texttt{maze}
  for $M=2,3,4$ UGVs. Solid: $1{,}000$ episodes per team size; dashed
  (online planners): $50$ episodes; bands $\pm1$ s.e.}
  \vspace{-4mm}
  \label{fig:multi}
\end{figure}

%% file: figures/fig_single_robot.tex
\begin{figure}[t]
  \centering
  \includegraphics[width=\linewidth]{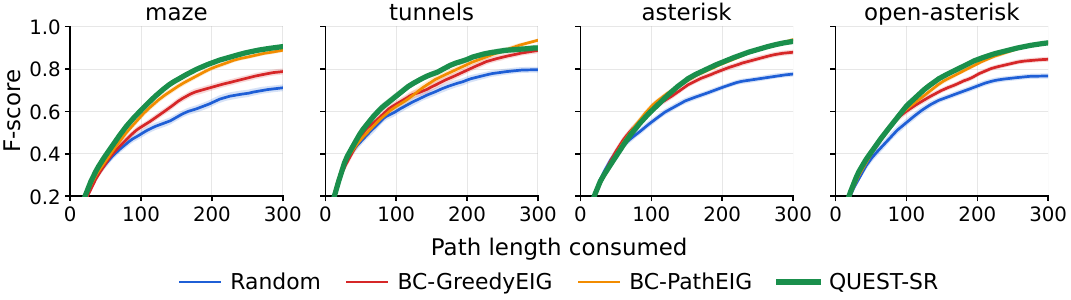}
  \caption{\textbf{A single UGV running \questSR{} finds objects sooner.}
  F-score versus path length on the training map (\texttt{maze}) and three
  unseen maps; $50$ episodes per map, bands $\pm1$ s.e. \questSR{} leads
  throughout on \texttt{maze} and early on \texttt{tunnels} and
  \texttt{open-asterisk}; \bcPath{} catches up as the budget runs out.}
  \label{fig:single}
\end{figure}

%% file: figures/fig_hetero_combined.tex
\begin{figure}[t]
  \centering
  \begin{subfigure}[b]{0.56\linewidth}
    \centering
    \includegraphics[width=\linewidth]{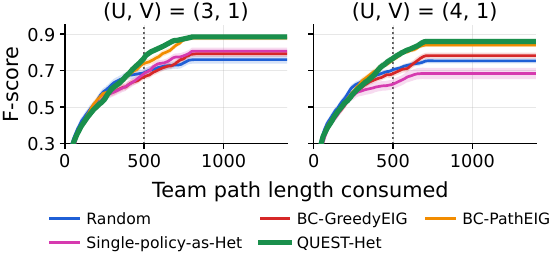}
    \caption{Two unseen compositions. \questHet{} pulls ahead mid-budget
    (dotted line) before \bcPath{} catches up.}
    \label{fig:hetero_composition}
  \end{subfigure}\hfill
  \begin{subfigure}[b]{0.41\linewidth}
    \centering
    \includegraphics[width=\linewidth]{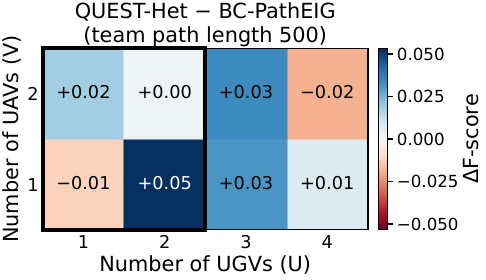}
    \caption{Gain over \bcPath{} at path length $500$. Black borders:
    training compositions.}
    \label{fig:hetero_gap}
  \end{subfigure}
  \caption{\textbf{One heterogeneous policy coordinates team compositions
  it never trained on.} \questHet{} is trained with $U,V\in\{1,2\}$ ($U$
  UGVs, $V$ UAVs) and evaluated without fine-tuning on \texttt{maze};
  $25$ episodes per composition, bands $\pm1$ s.e.}
  \label{fig:hetero_combined}
\end{figure}

%% file: sections/06_discussion.tex
\section{Discussion and Conclusion}
\label{sec:discussion}

We have shown that robot teams search better when each decision is valued
by the search state it leaves behind rather than by the route it drives.
Learned this way, one policy family coordinates single robots, homogeneous
teams, and air--ground fleets from information teams already share, and
its advantage grows as robots contend for the same ground. The comparisons
(summarized in App.~\ref{appx:components}) also mark where imitation suffices: on open
maps and late in the budget, the best route and the best resulting state
coincide. In practice, imitate a planner
when routes are easy to undo, and learn post-route value when terrain,
teammates, or a binding budget make each commitment hard to reverse.
Broadcasting the posterior and each robot's committed route was enough for
a division of labor to emerge without learned messages, a centralized
critic, or assigned roles.

The next step is to carry \quest{} from simulation to the field, and
because every decision reads the shared posterior, each stage can build on
the same formulation. Training across maps, densities,
and team sizes, with a sparse $O(|\Scal|r^2)$ graph for wider areas
(App.~\ref{appx:efficiency}), would replace one policy per map
(App.~\ref{appx:ablations_extended}) with a general search policy. A
campaign with one UAV and one UGV at our ground-vehicle site would then
test the learned failure recovery on hardware. In the field, a language
model could turn reports such as ``survivors were last seen near the
river'' into belief updates, and a posterior over moving targets would
take the formulation from search to tracking.

%% file: sections/A1_appendix.tex
\suppressfloats[t]
\section*{Appendix}
\addcontentsline{toc}{section}{Appendix overview}

\begin{itemize}\itemsep0pt
\item \textbf{App.~\ref{appx:setting}, Setting:} environments, sensor
  model, protocols, sensor operating points, and evaluation conventions.
\item \textbf{App.~\ref{appx:method}, Method details:} network and node
  features, reward details, training, baselines, the semi-Markov variant,
  and hyperparameters.
\item \textbf{App.~\ref{appx:results}, Additional results:} seed
  replicates, the $1{,}000$-episode team evaluation, the claim-map
  intervention, trajectory diagnostics, heterogeneous grids and roles, the
  field-site map, robustness, and tuning sweeps.
\item \textbf{App.~\ref{appx:repro}, Compute and broader impact.}
\end{itemize}

\section{Setting}
\label{appx:setting}

\subsection{Environments and sensing}
\label{appx:env_sensing}

\input{tables/tab_env_summary}

\paragraph{Searchable cells and padding.}
The searchable region dilates the UGV-traversable mask by one cell, adding
cells a UGV can see from an adjacent road but cannot occupy. Environments
with a UAV use a $32\times32$ grid. The extra border is a passive pad with
$\bel=0$ that lets the largest UAV tile ($8\times8$) align with the grid; it
is never sensed or scored.

\paragraph{Observation model.}
Each robot--cell observation has a noise level $\sigma\in[0,1]$ set by the
platform and geometry. The observation $o_c\in[0,1]$ follows a truncated
exponential likelihood that moves smoothly from perfect ($\sigma=0$) to
uninformative ($\sigma=1$) measurements. The sharpness
$\zeta_\sigma=\tan\!\big(\tfrac{\pi}{2}(1-\sigma)\big)$ is large for a
precise sensor and zero for an uninformative one:
\begin{equation}
\label{eq:likelihood}
p(o_c\mid\theta_c,\sigma)=\frac{\zeta_\sigma}{e^{\zeta_\sigma}-1}\,
\exp\!\big(\zeta_\sigma(1-\nu_c)\big),\qquad
\nu_c=\begin{cases}o_c & \theta_c=0,\\ 1-o_c & \theta_c=1.\end{cases}
\end{equation}
The likelihood ratio is
$p(o_c\mid1,\sigma)/p(o_c\mid0,\sigma)=\exp\!\big(\zeta_\sigma(2o_c-1)\big)$,
so the exact Bayes update adds one term to the log-odds of the cell:
\begin{equation}
\log\frac{\bel_c'}{1-\bel_c'}=\log\frac{\bel_c}{1-\bel_c}+\zeta_\sigma(2o_c-1).
\end{equation}
Observations above $0.5$ raise the posterior and those below lower it.

\paragraph{Entropy and expected information gain.}
Uncertainty is the total Bernoulli entropy
$\Hent(\bel)=-\sum_{c\in\Scal}\big(\bel_c\log\bel_c+(1-\bel_c)\log(1-\bel_c)\big)$
with $0\log0=0$. The planners use the expected information gain
$\eig(\bel,a)=\Hent(\bel)-\mathbb{E}_{o\sim p(\cdot\mid\bel,a)}\big[\Hent(\bel'(o))\big]$,
where $\bel'(o)$ is the posterior after the observations $o$ of action $a$.
The RL reward uses the realized reduction $\Hent(\bel)-\Hent(\bel')$
instead.

\paragraph{UGV sensing.}
At every cell $p$ it visits, a UGV observes all cells within Euclidean
distance $3$ (physical range $90$\,m). The noise level depends on the
distance $d_E(p,c)$:
$\sigma_c=0.05$ for $d_E\le1$, $0.20$ for $1<d_E\le2$, and $0.45$ for
$2<d_E\le3$. At reset, each robot starts at a uniformly random traversable
cell and receives one free observation before its first decision.

\paragraph{UAV actions and motion.}
A UAV action selects one tile from a non-overlapping grid of
$f_k\times f_k$ tiles at altitude $k\in\{0,1,2\}$, with $f=(2,4,8)$ and
noise $(0.15,0.25,0.35)$. The $32\times32$ grid has $256$, $64$, and $16$
tiles at the three altitudes. Only tiles whose center is searchable are
feasible. The UAV flies axis-aligned (first $x$, then $y$) at $3$ cells
per tick. A move from tile center $(x,y)$ at altitude $k$ to $(x',y')$ at
$k'$ costs $|x-x'|+|y-y'|+|k-k'|$ path-budget units. During flight the
camera observes the $f_{k'}\times f_{k'}$ footprint around each traversed
cell, and no cell is observed twice in one flight.

\paragraph{Budgets and termination.}
Table~\ref{tab:env_summary} lists training budgets and
Table~\ref{tab:protocol} evaluation budgets. The heterogeneous setting has
separate UGV and UAV team budgets. An episode is truncated when a path
budget or the decision cap is exhausted. It terminates when the search is
\emph{settled}: every cell for a single robot, and for teams $95\%$ of
searchable cells with $\bel_c<0.05$ or $\bel_c>0.9$.

\subsection{Training and evaluation protocols}
\label{appx:protocol}

Table~\ref{tab:protocol} compares the training and evaluation protocol of
every setting. Evaluation episodes are fixed per episode index, so every
method sees the same object placements and start positions.

\begin{table}[h]
\centering
\small
\setlength{\tabcolsep}{4pt}
\begin{tabular}{@{}lccc@{}}
\toprule
& Single UGV & UGV team & UAV--UGV team \\
\midrule
\quest{} training map & \texttt{maze} & \texttt{maze} & \texttt{maze} \\
BC training map & \site{} & \site{} (per robot) & \site{} (UGVs) \\
Team size: train $\to$ eval & --- & $M\in\{2,3,4\}\to\{2,3,4\}$ & $(U,V)\in\{1,2\}^2\to\{1,..,4\}^2$ \\
Object density: train $\to$ eval & $0.1\to0.03$ & $0.1\to0.03$ & $0.1\to0.03$ \\
Decision cap $T$: train $\to$ eval & $35\to12$ or $15$ & $35\to35$ & $80\to60$ \\
Path budget $B$: train $\to$ eval & $600\to300$ & $600\to500$ & $(400,1200)\to(400,1000)$ \\
Evaluation episodes per cell & $50$ & $1{,}000$ ($50$ for planners) & $25$ \\
Training seeds & $3$ & $3$ & $1$ \\
\bottomrule
\end{tabular}
\vspace{1mm}
\caption{\textbf{Training and evaluation protocols.} Team budgets are
shared by the team; heterogeneous budgets are $(B_{\mathrm{UGV}},
B_{\mathrm{UAV}})$ per platform type. Training multiplies $T$ and $B$ by
independent factors drawn from $\mathrm{Unif}(0.7,1.3)$ in every episode.
Single-UGV evaluation uses $T=12$ on \texttt{maze} and \texttt{open-asterisk}
and $T=15$ on \texttt{asterisk} and \texttt{tunnels}. The \site{}
evaluation uses budgets scaled to the map (App.~\ref{appx:site}).}
\vspace{-5mm}
\label{tab:protocol}
\end{table}

\subsection{Sensor operating points and platform complementarity}
\label{appx:sensor_points}

\begin{table}[t]
\centering
\small
\setlength{\tabcolsep}{4.5pt}
\begin{tabular}{@{}llcccccc@{}}
\toprule
Platform & Mode & $\sigma$ & Cells per obs. & TPR & FPR & $\mathbb{E}[\mathrm{LLR}]$ & Obs.\ to $0.9$ \\
\midrule
UGV & range $\le1$ & $0.05$ & $4$ & $0.998$ & $0.002$ & $10.71$ & $0.4$ \\
UGV & range $(1,2]$ & $0.20$ & $8$ & $0.823$ & $0.177$ & $1.37$ & $3.2$ \\
UGV & range $(2,3]$ & $0.45$ & $16$ & $0.642$ & $0.358$ & $0.22$ & $19.7$ \\
UAV & $2\times2$ tile & $0.15$ & $4$ & $0.889$ & $0.111$ & $2.30$ & $1.9$ \\
UAV & $4\times4$ tile & $0.25$ & $16$ & $0.770$ & $0.230$ & $0.89$ & $4.9$ \\
UAV & $8\times8$ tile & $0.35$ & $64$ & $0.693$ & $0.307$ & $0.43$ & $10.3$ \\
\bottomrule
\end{tabular}
\vspace{1mm}
\caption{\textbf{Operating points of the sensor model.} TPR and FPR
threshold a single observation at $o=0.5$. $\mathbb{E}[\mathrm{LLR}]$ is
the expected log-likelihood ratio of one observation of an occupied cell.
\emph{Obs.\ to $0.9$} is $\ln 81/\mathbb{E}[\mathrm{LLR}]$, the expected
number of observations that move an occupied cell from prior $0.1$ to
posterior $0.9$.}
\vspace{-5mm}
\label{tab:sensor}
\end{table}

For a single observation of an occupied cell, the likelihood of
Eq.~\ref{eq:likelihood} is proportional to $e^{\zeta o}$ on $[0,1]$. Hence
$\mathrm{TPR}=P(o>0.5\mid\theta=1)=(e^{\zeta}-e^{\zeta/2})/(e^{\zeta}-1)$,
and by symmetry $\mathrm{FPR}=1-\mathrm{TPR}$. The mean observation is
$\mathbb{E}[o\mid\theta=1]=1/(1-e^{-\zeta})-1/\zeta$, which gives
$\mathbb{E}[\mathrm{LLR}]=\zeta\,(2\,\mathbb{E}[o\mid\theta=1]-1)$.
Moving the log-odds from $\ln(0.1/0.9)$ to $\ln(0.9/0.1)$ requires a total
LLR of $\ln81\approx4.39$. Table~\ref{tab:sensor} evaluates these
quantities for every noise level.

The table shows why the platforms complement each other. A close-range
UGV observation resolves a cell in about one observation, but it covers
only four cells and the UGV must drive there. The widest UAV footprint
covers $64$ cells at once and collects about $64\times0.43\approx27$ nats
per observation while flying over obstacles at three times the UGV's
speed, but each cell needs about ten observations. UAVs are
therefore better suited to screening and UGVs to confirming, and the
heterogeneous policy has to learn this split. The noise levels follow
the operating values of our prior field deployment on this task
\citep{gupta2025efficient}; they are not calibrated to a specific camera
or range sensor.

\subsection{Evaluation metrics and statistics}
\label{appx:eval_conventions}

\paragraph{F-score.}
A cell is predicted positive if and only if $\bel_c>0.9$. Counting true
positives (TP), false positives (FP), and false negatives (FN) over
searchable cells, $F=2\mathrm{TP}/(2\mathrm{TP}+\mathrm{FP}+\mathrm{FN})$,
with $F=0$ when the denominator is zero. Curves index F-score by consumed
path length (the team total in team settings). After an episode ends, its final F-score is
carried forward to later checkpoints.

\paragraph{Checkpoints.}
Single-robot tables use path length $150$, $200$, $250$, and $300$ (the
end of the evaluation budget). UGV-team tables use team path length $500$
(the end of the team budget) unless stated otherwise. Heterogeneous tables
use team path length $500$, summing UGV and UAV movement cost, or the
end of the budget where stated. Robot-failure
columns use slightly earlier checkpoints (App.~\ref{appx:robustness_protocols}).

\paragraph{Statistics.}
Error bars and $\pm$ values are one standard error over evaluation
episodes. Unless stated otherwise, $p$-values are two-sided Welch $t$-tests
on per-episode F-scores at the stated checkpoint. Paired tests are used
where two conditions share episodes (claim-map masking, block-level
differences).

\section{Method details}
\label{appx:method}

\subsection{Graph attention network and node features}
\label{appx:gnn_details}

\paragraph{Attention layer.}
Each of the $L=4$ layers computes, for each of $H=8$ heads,
\begin{equation}
\label{eq:appx_attn}
\mathbf{h}'_c=\sum_{c'\in\mathcal{N}(c)}\omega_{cc'}\,\Theta \mathbf{h}_{c'},\quad
\omega_{cc'}=\operatorname*{softmax}_{c'\in\mathcal{N}(c)}\,\mathrm{LeakyReLU}\big(\mathbf{a}^\top[\Theta \mathbf{h}_c\,\|\,\Theta \mathbf{h}_{c'}\,\|\,\Theta_z z_{cc'}]\big),
\end{equation}
where $\mathbf{h}_c$ is the feature vector of cell $c$, $\omega_{cc'}$ the
attention it pays to cell $c'$, $\Theta$, $\Theta_z$, and $\mathbf{a}$ are
learned, $\|$ is concatenation, and $z_{cc'}=1/(d_M(c,c')+1)$ is the edge
feature. The heads are concatenated and
followed by ReLU and layer normalization. The neighborhood
$\mathcal{N}(c)$ contains $c$ itself and every searchable $c'$ with
$z_{cc'}\ge0.10$ ($0.125$ for policies that include UAVs).

\paragraph{Node features.}
Let $p$ be the acting robot's cell, $\beta$ and $\tau$ the consumed
fractions of path budget and decision cap, and
$\bar B=\max(0,B-\ell_{\mathrm{used}})/1000$ and
$\bar T=\max(0,T-n_{\mathrm{used}})/100$ the remaining budgets in absolute
units. The single-UGV features are
$\mathbf{x}_c=[\bel_c,\,\mathbf{1}[c=p],\,\beta,\,\tau,\,\bar B,\,\bar T]$.
A single UAV at altitude $k\in\{0,1,2\}$ uses the same belief and budget
features and adds the distance $d_M(c,p)$ and the scaled altitude $k/2$. Its
position indicator is split into three, one per altitude, so that
$\mathbf{1}[c=p]$ is set only in the channel of the current $k$. The UGV-team features are
\begin{equation}
\label{eq:appx_mr_features}
\mathbf{x}_c=\Big[\bel_c,\ \mathbf{1}[c=p],\ \kappa_c,\
\textstyle\sum_{j\ne i}\mathbf{1}[c=p_j],\
\sum_{j\ne i}\mathbf{1}[c=g_j],\ \beta,\ \tau,\ \bar B,\ \bar T\Big],
\end{equation}
where $p_j$ and $g_j$ are teammate $j$'s position and current waypoint and
$\kappa_c$ is the claim map (Eq.~\ref{eq:claim_map}). All teammate
channels are sums over teammates, so the input size does not depend on the
team size, and the features do not depend on teammate order.

\paragraph{Heterogeneous policy.}
The heterogeneous policy uses one shared attention backbone. A
type-specific linear projection maps each platform's features into it, and
the policy reads out a UGV Q-head and a UAV Q-head. The UGV features add
counts of other UGVs and of UAVs at each cell and a platform-type bit. The
UAV features mirror them and add the altitude indicators. The belief,
claim map, and per-type budget channels are shared by both.

\subsection{Reward details}
\label{appx:reward_details}

Table~\ref{tab:env_summary} lists all reward coefficients. Three details
complete Eqs.~\ref{eq:reward}--\ref{eq:team_reward}. First, single-robot
UAV path length $\ell_n$ is the flight cost of App.~\ref{appx:env_sensing}.
Second, in heterogeneous teams the step cost is type-specific
($c_\ell=0.01$ per UGV cell, $0.02$ per UAV unit), and the team distance
$\ell_e$ sums UGV cells and UAV movement cost. The completion potential
uses the average of the UGV and UAV remaining-budget fractions as
$1-\beta$. Third, the resolved fraction $u$ counts cells with
$\bel_c\notin[m,1-m]$, with $m=0.1$ ($m=0.15$ for the single UAV, whose
noisier sensor otherwise makes the threshold hard to reach). We use a
resolved-cell criterion rather than an entropy fraction because
altitude-tiered UAV noise leaves every cell with a residual entropy that
an entropy threshold cannot get below.

The progress score of Eq.~\ref{eq:completion} is a special case of
\begin{equation}
\label{eq:completion_general}
\Phi=R_0\,\max\Big(0,\,\frac{u-u^\star}{1-u^\star}\Big)^{\alpha}(1-\beta),
\end{equation}
with threshold $u^\star=0.5$ and exponent $\alpha=2$.
Table~\ref{tab:sensitivity} reports other values of $\alpha$.

\subsection{Training implementation}
\label{appx:training_details}

\paragraph{Collection and updates.}
Sixteen parallel workers collect episodes into one replay buffer (capacity
$10^6$ transitions). A transition is one completed decision, of one robot
in team settings. After every $256$ new transitions, the learner takes
$\lceil 10\cdot256/12\rceil=214$ gradient steps on mini-batches of $12$, so
each transition is sampled about ten times on average. Heterogeneous
training keeps a UGV buffer and a UAV buffer and splits the gradient steps
between the two types in proportion to their buffer sizes. Optimization
uses Adam (learning rate $3\times10^{-4}$), gradient clipping at norm
$10$, and bf16 mixed precision.

\paragraph{Exploration and training length.}
Exploration is $\epsilon$-greedy, decaying linearly from $1.0$ to $0.1$
over the first $50{,}000$ transitions ($80{,}000$ for the single UAV and
heterogeneous teams). The first training seeds were run to
$86{,}287$ decisions (single UGV), $64{,}160$ robot decisions (UGV team),
and $68{,}419$ robot decisions (heterogeneous team). The additional seeds
of App.~\ref{appx:seeds} were run to the same lengths.

\paragraph{Checkpoint selection.}
Every $4{,}096$ transitions, the greedy policy is evaluated for $50$
episodes on the \emph{training} environment (\texttt{maze},
$\rho=0.1$, randomized training budgets), scored by undiscounted training
return. Single-robot policies use the best such checkpoint, saved only if
its score also beats the previous best on a second, independent
$50$-episode evaluation. Team policies use the final checkpoint. No
evaluation map, evaluation budget, or F-score enters checkpoint
selection.

\paragraph{Behavior cloning.}
The BC policies use the \quest{} architecture. We collect $50{,}000$ to
$250{,}000$ state--action pairs from the planners (\greedyEIG{} or
\pathEIG{}) with no exploration on the \site{} map, and minimize the
cross-entropy between the softmax of the network outputs and the expert
action. Training runs for up to $10{,}000$ epochs with early stopping on a
$20\%$ validation split. UAV BC policies are trained in the same way from
UAV planners. In teams, each robot runs the single-robot BC policy of its
type.

\subsection{Planners}
\label{appx:pathexpert}

Given belief $\bel$ and robot cell $p$, the path-integral planner of
\citet{gupta2025efficient} runs breadth-first search from $p$ and
estimates the reward accumulated along the shortest path to each
candidate endpoint $g$ by Monte Carlo simulation of observations ($10$
samples for the belief update and $25$ for the reward), and chooses
\begin{equation}
g^\star=\arg\max_g\ \frac{\hat R(p\to g)}{1+\xi\,d(p,g)},\qquad\xi=0.2,
\end{equation}
where $d(p,g)$ is the shortest-path length. \pathEIG{} uses EIG as the
per-cell reward and \pathNATS{} uses the NATS score \citep{ghods2021nats}.
The greedy planners score only the endpoint. In teams, every robot applies
the same rule to the shared belief when it becomes ready. The per-decision
cost grows with $|\Scal|^2$ times the number of Monte Carlo samples, which
is why the planners were evaluated on $50$ episodes.

\subsection{Semi-Markov variant}
\label{appx:smdp}

A waypoint is an option of variable duration $\ell_n$. The semi-Markov
optimality equation \citep{sutton1999options} discounts the bootstrap by
the option's duration,
\begin{equation}
\label{eq:smdp_bellman}
Q^\star(s_n,a_n)=\mathbb{E}\Big[\,\sum_{t=0}^{\ell_n-1}\gamma^{t}r_{n,t}+\gamma^{\ell_n}\max_{a'}Q^\star(s_{n+1},a')\Big],
\end{equation}
where $r_{n,t}$ is the reward at tick $t$ of the option. With a per-tick
discount near one, long detours pay an opportunity cost before the
bootstrap. For example, $\gamma=0.998$ discounts the bootstrap of a
$20$-cell route by $0.96$ and of a $100$-cell route by $0.82$.

\paragraph{What we tried.}
We discounted the bootstrap by $\gamma^{\ell_n}$ with
$\gamma\in\{0.997,0.998,0.999\}$. With fixed budgets, the single-UGV
variant learned useful policies after about $200{,}000$ transitions and
was robust to $\gamma\in\{0.997,0.998\}$. Combined with randomized budgets
in team and heterogeneous training, however, training curves collapsed.

\paragraph{Why the per-decision target.}
Route duration already enters the reward through the step cost and the
efficiency term, so $\gamma^{\ell_n}$ adds a second duration preference, and
randomized budgets widen the distributions of both returns and route
durations. The per-decision target of Eq.~\ref{eq:target} was stable in
every setting, so all reported results use it.

\subsection{Hyperparameters}
\label{appx:hyperparams}

Table~\ref{tab:hyperparams} collects the network, optimization, and
data-collection settings described above.

\input{tables/tab_hyperparams}

\section{Additional results}
\label{appx:results}

\subsection{Training-seed replicates}
\label{appx:seeds}

The main-text results replicate across training seeds. We trained two
additional seeds of the single-UGV and UGV-team configurations, identical
to the first in configuration, training length, checkpoint rule, and
evaluation episodes. Table~\ref{tab:seeds_sr} reports every single-robot
cell and Table~\ref{tab:seeds_mr} every team cell. All single-robot seeds
and baselines are evaluated in one run on the same $50$ episodes per map,
the run behind Fig.~\ref{fig:single}.

\begin{table}[h]
\centering
\small
\setlength{\tabcolsep}{5pt}
\begin{tabular}{@{}llcccc@{}}
\toprule
Map & Seed & $150$ & $200$ & $250$ & $300$ \\
\midrule
\multirow{3}{*}{\texttt{maze}} & 0 & $+0.034$ & $+0.026$ & $+0.022$ & $+0.017$ \\
& 1 & $+0.017$ & $+0.027$ & $+0.034^{*}$ & $+0.031^{*}$ \\
& 2 & $+0.013$ & $+0.023$ & $+0.017$ & $+0.022$ \\
\midrule
\multirow{3}{*}{\texttt{tunnels}} & 0 & $+0.035$ & $+0.023$ & $+0.002$ & $-0.036^{*}$ \\
& 1 & $+0.021$ & $+0.008$ & $-0.009$ & $-0.037^{*}$ \\
& 2 & $+0.020$ & $+0.000$ & $-0.021$ & $-0.041^{*}$ \\
\midrule
\multirow{3}{*}{\texttt{asterisk}} & 0 & $+0.007$ & $+0.007$ & $+0.000$ & $-0.008$ \\
& 1 & $-0.004$ & $-0.002$ & $-0.005$ & $-0.025^{*}$ \\
& 2 & $-0.002$ & $+0.006$ & $+0.006$ & $-0.002$ \\
\midrule
\multirow{3}{*}{\texttt{open-asterisk}} & 0 & $+0.024$ & $+0.018$ & $+0.005$ & $-0.001$ \\
& 1 & $+0.012$ & $+0.015$ & $-0.009$ & $-0.032^{*}$ \\
& 2 & $+0.023$ & $+0.023$ & $+0.009$ & $-0.004$ \\
\bottomrule
\end{tabular}
\vspace{1mm}
\caption{\textbf{\questSR{} leads on \texttt{maze} for every seed and
early on the unseen maps.} $\Delta F$ (\questSR{} minus \bcPath{}) at path
length $150$--$300$, $50$ episodes per cell; seed 0 is the policy in the
main text. $^{*}$Welch $p<0.05$.}
\vspace{-5mm}
\label{tab:seeds_sr}
\end{table}

\begin{table}[h]
\centering
\small
\setlength{\tabcolsep}{5pt}
\begin{tabular}{@{}lcccc@{}}
\toprule
Seed & $M=2$ & $M=3$ & $M=4$ & Growth of lead, $M=2\to4$ \\
\midrule
0 & $0.915\pm0.008$ & $0.922\pm0.007$ & $0.913\pm0.005$ & $+0.046\pm0.014$ ($p=0.001$) \\
1 & $0.923\pm0.006$ & $0.892\pm0.010$ & $0.900\pm0.007$ & $+0.025\pm0.013$ ($p=0.065$) \\
2 & $0.926\pm0.007$ & $0.918\pm0.007$ & $0.908\pm0.009$ & $+0.030\pm0.016$ ($p=0.061$) \\
\midrule
\bcPath{} & $0.901$ & $0.886$ & $0.853$ & \\
\bottomrule
\end{tabular}
\vspace{1mm}
\caption{\textbf{Every training seed leads \bcPath{} at every team size.}
F-score of \questMR{} at team path length $500$ on the first $50$-episode
block. Growth: $[F(4)-F_{\mathrm{BC}}(4)]-[F(2)-F_{\mathrm{BC}}(2)]$, paired
per episode.}
\vspace{-5mm}
\label{tab:seeds_mr}
\end{table}

\paragraph{Reading the replicates.}
The two results the paper relies on replicate. The first is the lead on
the constrained training map ($12/12$ positive cells, $+0.013$ to
$+0.034$). The second is the growth of the team lead with team size, which
is positive for every seed. On the unseen maps every seed leads at path
length $150$ on \texttt{tunnels} and \texttt{open-asterisk} and is at
parity on \texttt{asterisk}; by path length $300$ \bcPath{} has caught up
on the open maps (across-seed mean $\Delta F$ of $-0.012$ on
\texttt{asterisk} and $-0.013$ on \texttt{open-asterisk}) and leads on
\texttt{tunnels} ($-0.038$). The largest per-seed drop in \questMR{}'s
F-score from $M=2$ to $M=4$ is $0.023$, versus $0.048$ for \bcPath{}.

\subsection{Team evaluation over 1{,}000 episodes}
\label{appx:e12}

The team lead is consistent across blocks of $50$ episodes and peaks
mid-mission. For each team size we evaluate Random and the four learned policies on
the same $1{,}000$ episodes and split them into $20$ fixed blocks of $50$.
The first block is the $50$-episode evaluation set used for the online
planners and stress tests (e.g., Table~\ref{tab:robustness}). Table~\ref{tab:e12}
reports the lead over \bcPath{} at every checkpoint. After path length
$100$, \questMR{} leads in at least $19$ of $20$ blocks at every team size,
and no block reverses the $M=3$ or $M=4$ comparison at the end of the
budget. The growth of the lead from $M=2$ to $M=4$ is $+0.019\pm0.003$
over \bcPath{} ($18/20$ blocks, paired $p=5.1\times10^{-6}$) and
$+0.053\pm0.005$ over \spMR{} ($19/20$, $p=7.2\times10^{-9}$).

\begin{table}[h]
\centering
\small
\setlength{\tabcolsep}{5pt}
\begin{tabular}{@{}lccccc@{}}
\toprule
Team size & $100$ & $200$ & $300$ & $400$ & $500$ \\
\midrule
$M=2$ & $+0.026$ ($17$) & $+0.050$ ($20$) & $+0.041$ ($20$) & $+0.030$ ($20$) & $+0.016$ ($19$) \\
$M=3$ & $+0.015$ ($17$) & $+0.038$ ($20$) & $+0.048$ ($20$) & $+0.038$ ($20$) & $+0.027$ ($20$) \\
$M=4$ & $+0.008$ ($12$) & $+0.021$ ($19$) & $+0.041$ ($20$) & $+0.043$ ($20$) & $+0.035$ ($20$) \\
\bottomrule
\end{tabular}
\vspace{1mm}
\caption{\textbf{The team lead peaks mid-mission at every team size.}
Lead of \questMR{} over \bcPath{}, mean over $20$ blocks of $50$ episodes;
parentheses count blocks with a positive lead.}
\vspace{-5mm}
\label{tab:e12}
\end{table}

\subsection{Summary of comparisons}
\label{appx:components}

Table~\ref{tab:components} collects the main comparisons and what each one
isolates.

\begin{table}[h]
\centering
\small
\setlength{\tabcolsep}{3.5pt}
\begin{tabular}{@{}lllr@{}}
\toprule
Comparison & What differs from \quest{} & Setting & $\Delta F$ \\
\midrule
\bcPath{} & imitates a route score; no teammate inputs & $M=4$ & $+0.035$ \\
& & one UGV, \texttt{maze} & $+0.013$ to $+0.034$ \\
\pathNATS{} & online planner; no learning & $M=2\to4$ & $-0.019\to+0.056$ \\
\spMR{} & no teammate inputs; trained alone & $M=4$ & $+0.071$ \\
Claim zeroed$^\dagger$ & claim input removed at test time & $M=4$ & $+0.039$ to $+0.060$ \\
\spHet{} & no type heads or teammate inputs & $(U,V)=(3,1)$ & $+0.086$ \\
\bottomrule
\end{tabular}
\vspace{1mm}
\caption{\textbf{What each comparison isolates.} $\Delta F$: \quest{} minus
the comparison at the setting shown (\S\ref{sec:exp_multi}--\S\ref{sec:exp_hetero});
heterogeneous row at team path length $500$. $^\dagger$Same policy and
episodes, with and without its claim input.}
\vspace{-5mm}
\label{tab:components}
\end{table}

\subsection{Claim-map intervention}
\label{appx:masking}

This intervention tests whether the trained policy actually uses its view
of teammates' routes. We evaluate \questMR{} on the same $50$ episodes twice:
once as trained and once with its claim input set to zero. The weights and
all other inputs are unchanged. Table~\ref{tab:masking} reports the
per-episode drop in F-score.

\begin{table}[h]
\centering
\small
\setlength{\tabcolsep}{6pt}
\begin{tabular}{@{}lccc@{}}
\toprule
Budget checkpoint & $M=2$ & $M=3$ & $M=4$ \\
\midrule
$50\%$ & $0.039$ ($p=0.003$) & $0.055$ ($p=10^{-4}$) & $0.046$ ($p=10^{-4}$) \\
$75\%$ & $0.015$ ($p=0.18$) & $0.049$ ($p=4\times10^{-6}$) & $0.060$ ($p=2\times10^{-6}$) \\
$100\%$ & $0.023$ ($p=0.041$) & $0.021$ ($p=0.005$) & $0.039$ ($p=3.1\times10^{-4}$) \\
\bottomrule
\end{tabular}
\vspace{1mm}
\caption{\textbf{Zeroing the claim map costs more as the team grows.}
Mean drop in F-score when only the claim input is zeroed at test time, by
fraction of the team budget consumed; paired over $50$ episodes.}
\vspace{-5mm}
\label{tab:masking}
\end{table}

The mean cost across checkpoints rises from $0.026$ ($M=2$) to $0.042$
($M=3$) and $0.048$ ($M=4$). The difference between the $M=4$ and $M=2$
costs is $+0.006\pm0.017$ at $50\%$ ($p=0.70$), $+0.045\pm0.016$ at $75\%$
($p=0.004$), and $+0.016\pm0.015$ at $100\%$ ($p=0.28$). At $50\%$ the two
team sizes pay a similar cost, and at $100\%$ both approach their F-score
ceiling. Zeroing an input measures what the trained policy relies on, not
what the channel contributes during training.

\subsection{Trajectory diagnostics}
\label{appx:trajectory}

These diagnostics measure how a policy moves between regions of a map.
Regions are the communities found by greedy modularity maximization
\citep{clauset2004finding} on the search graph $\Gsearch$ of each map (searchable cells,
four-connected). We
record the robot's region at every decision epoch. The robot \emph{exits} a
region when two consecutive decisions start in different regions.
\emph{Resolved before exit} is the fraction of the exited region's cells
with $\bel_c\le0.1$ or $\bel_c\ge0.9$ at that moment, averaged over the
exits in an episode. A \emph{re-entry} is a decision that starts in a
region the robot has exited before.
Table~\ref{tab:trajectory_full} gives the values with standard errors
($50$ episodes per policy and map, the evaluation protocol of
\S\ref{sec:exp_single}).

\begin{table}[h]
\centering
\small
\setlength{\tabcolsep}{4pt}
\begin{tabular}{@{}lcccc@{}}
\toprule
& \multicolumn{2}{c}{Resolved before exit} & \multicolumn{2}{c}{Re-entries} \\
\cmidrule(lr){2-3}\cmidrule(lr){4-5}
Map & \questSR{} & \bcPath{} & \questSR{} & \bcPath{} \\
\midrule
\texttt{maze} & $0.843\pm0.006$ & $0.740\pm0.008$ & $2.12\pm0.12$ & $2.76\pm0.12$ \\
\texttt{tunnels} & $0.856\pm0.009$ & $0.824\pm0.006$ & $2.80\pm0.29$ & $4.18\pm0.11$ \\
\texttt{asterisk} & $0.858\pm0.004$ & $0.785\pm0.005$ & $2.94\pm0.17$ & $3.24\pm0.10$ \\
\texttt{open-asterisk} & $0.864\pm0.005$ & $0.797\pm0.006$ & $3.28\pm0.14$ & $2.88\pm0.13$ \\
\bottomrule
\end{tabular}
\vspace{1mm}
\caption{\textbf{\questSR{} resolves more of each region before leaving
it on every map.} Means $\pm1$ s.e.\ over $50$ episodes per policy and
map; definitions in the text.}
\vspace{-5mm}
\label{tab:trajectory_full}
\end{table}

\subsection{Heterogeneous composition grid}
\label{appx:hetero_composition}

\questHet{} wins the most compositions while the budget binds, and
\bcPath{} once it saturates.
Tables~\ref{tab:c4_grid_pl500} and~\ref{tab:c4_grid_endpoint} report every
composition at team path length $500$ and at the end of the budget
($B_{\mathrm{UGV}}=400$, $B_{\mathrm{UAV}}=1000$, $T=60$, $\rho=0.03$, $25$
episodes per cell). At path length $500$, \questHet{} has the best
F-score on $7$ of $16$ compositions, including every one-UAV composition
with two or more UGVs. At the end of the budget, \bcPath{} is best on $14$
of $16$. On the one-UAV compositions at path length $500$, Welch tests of
\questHet{} against each baseline give the following ($n=25$ per side):
\begin{itemize}\itemsep0pt
\item vs.\ Random: $\Delta=+0.106,+0.082,+0.061$ for $U=2,3,4$
($p<0.001$, $0.006$, $0.008$);
\item vs.\ \bcGreedy{}: $\Delta=+0.093,+0.104,+0.084$ ($p<0.001$,
$<0.001$, $0.002$);
\item vs.\ \spHet{}: $\Delta=+0.049,+0.086,+0.142$ ($p=0.063$, $0.002$,
$<0.001$);
\item vs.\ \bcPath{}: $\Delta=+0.053,+0.031,+0.007$ ($p=0.044$ at $U=2$;
not significant at $U=3,4$).
\end{itemize}
Pooled over the three compositions (Table~\ref{tab:coordination}), the lead
over \bcPath{} is significant ($p<0.05$).

\input{tables/tab_c4_grid_pl500}
\input{tables/tab_c4_grid_endpoint}

\subsection{Heterogeneous roles}
\label{appx:roles}

\questHet{}'s UAV uses both screening and confirmation, where every
single-agent policy favors one. On two-UGV--one-UAV teams (\texttt{maze},
$25$ episodes), Table~\ref{tab:roles} (\S\ref{sec:exp_hetero}) measures the division of labor. \emph{Duplicate
coverage} is the fraction of sensed cells observed by more than one robot
(stricter than, and not comparable to, the redundant-cell metric of
Table~\ref{tab:coordination}). The UAV columns give the share of its
actions at the widest ($8\times8$) and narrowest ($2\times2$) footprints;
the remainder use the $4\times4$ footprint.

\subsection{Field-site map}
\label{appx:site}

\begin{figure}[h]
  \centering
  \includegraphics[width=\linewidth]{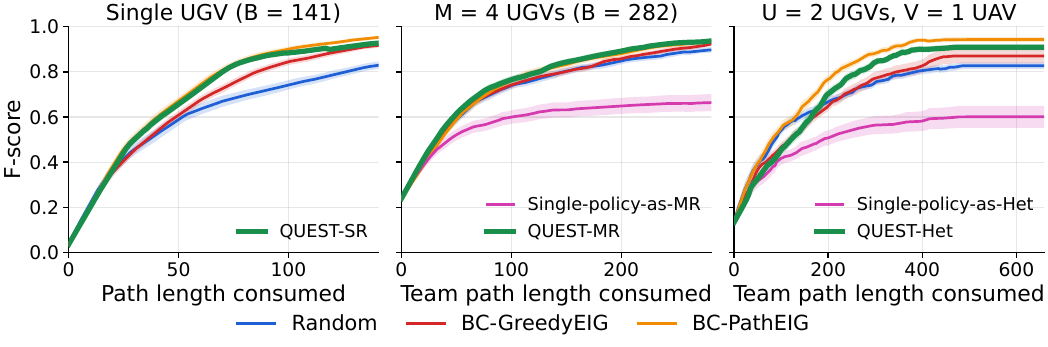}
  \caption{\textbf{On the \site{} map, \questMR{} tracks \bcPath{} at every
  budget.} F-score versus path length for the three settings of
  Table~\ref{tab:site}; bands $\pm1$ s.e.}
  \label{fig:site_curves}
\end{figure}

The \site{} map is a $30\times30$ digitization of the field site of our
ground-vehicle deployment \citep{gupta2025efficient} (\S\ref{sec:exp_setup}).
The \quest{} policies are transferred zero-shot from \texttt{maze}, while
the BC baselines were trained on this map. Budgets are scaled to the map's size: $B=141$ for one
UGV, $282$ for four UGVs, and $188$ (UGVs) and $471$ (UAV) for two UGVs
and one UAV. Decision caps do not bind, and $\rho=0.03$.
Table~\ref{tab:site} gives the end-of-budget F-scores and
Fig.~\ref{fig:site_curves} the full curves.

\begin{table}[h]
\centering
\small
\setlength{\tabcolsep}{6pt}
\begin{tabular}{@{}lccccc@{}}
\toprule
Setting & \quest{} & \bcPath{} & $\Delta F$ & $p$ & Episodes \\
\midrule
Single UGV & $0.927\pm0.008$ & $0.953\pm0.007$ & $-0.025$ & $0.021$ & $50$ \\
Four UGVs & $0.937\pm0.008$ & $0.936\pm0.010$ & $+0.001$ & $0.95$ & $50$ \\
Two UGVs, one UAV & $0.909\pm0.013$ & $0.943\pm0.010$ & $-0.034$ & $0.048$ & $25$ \\
\bottomrule
\end{tabular}
\vspace{1mm}
\caption{\textbf{On the \site{} map, \questMR{} ties \bcPath{}, the policy
trained there.} F-score at the end of the scaled budget, \quest{}
transferred zero-shot from \texttt{maze}. \questMR{} and \bcPath{} never
differ significantly at any checkpoint.}
\vspace{-5mm}
\label{tab:site}
\end{table}

\subsection{Robustness protocols}
\label{appx:robustness_protocols}

\paragraph{Communication outage.}
In each episode, $K=\min(4,M-1)$ robots are scheduled to lose
communication (three of four in Table~\ref{tab:robustness}). Each outage
starts at a team path length drawn (stratified) from $[1,s_{\max}B]$ and
lasts for a length drawn uniformly from $[1,d_{\max}B]$, with $B=500$ the
team budget. Table~\ref{tab:robustness} uses $s_{\max}=0.25$ and
$d_{\max}\in\{0.25,0.5\}$. A disconnected robot keeps moving and sensing, but
into a private copy of the belief taken when the outage starts.
Teammates see its last broadcast position and committed route, and it
sees the same stale view of them. On reconnection, its withheld
observations are applied to the shared belief. This is exact, because
per-cell Bayesian updates commute, and the resulting entropy reduction is
credited to the robot that collected the observations. The protocol
therefore models delayed sharing, not a permanent network partition.

\paragraph{Robot failure.}
At reset, $K$ failure times are drawn in $[1,f_{\max}\cdot B]$ (team
path length) and assigned to distinct robots, keeping at least one robot
alive. A failed robot stops moving, sensing, and contributing to the
belief at the end of the tick in which its failure time passes. Its route
is truncated and it is removed from teammates' inputs and from the claim
map, so teammates see it disappear. In heterogeneous teams, failures are
drawn per platform type.

\paragraph{Checkpoints for failure columns.}
Failures remove budget, so failure columns report F slightly earlier, near
the end of the team budget: at team path length $472.5$, $487.5$, $495$, and
$500$ for one failure before $f_{\max}=0.3,0.5,0.6,1.0$, and at $450$ for two
failures. These values are
\[
\min\big\{500,\ 0.3\,[(M-K)\cdot500+K\cdot(f_{\max}/2)\cdot500]\big\},
\]
where
$f_{\max}/2$ is the average failure time as a fraction of the budget.
The no-failure column uses $500$. Every method is
evaluated at the same checkpoint within a column. Each cell uses $50$
episodes, except one failure before $0.5$, which uses $75$.

\subsection{Communication-outage envelope and overlap}
\label{appx:c2_results}

\begin{figure}[h]
  \centering
  \includegraphics[width=0.55\linewidth]{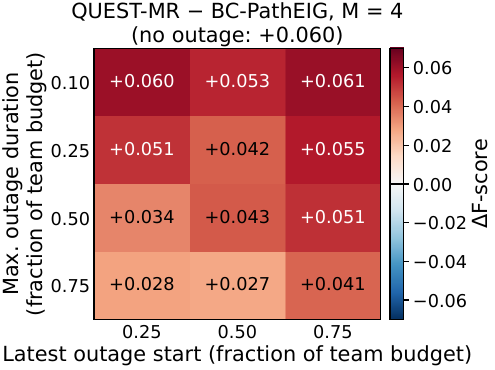}
  \caption{\textbf{Short outages barely dent the lead.} Lead of \questMR{}
  over \bcPath{} with four UGVs on \texttt{maze}, by maximum outage start
  (x) and maximum duration (y) as fractions of the team budget.}
  \label{fig:c2_envelope}
\end{figure}

\questMR{} leads under every outage we tested.
Figure~\ref{fig:c2_envelope} sweeps the maximum outage start $s_{\max}$ and the
maximum duration $d_{\max}$ for four UGVs ($50$ episodes per cell, F at team path
length $500$). The lead of \questMR{} over \bcPath{} is positive in every
evaluated cell, from $+0.027$ (start up to $50\%$, duration up to $75\%$)
to $+0.061$. Short outages barely reduce the lead, whenever they occur,
because much of the coordination benefit accrues outside the outage
window. Late outages barely reduce it either, whatever their length,
because most informative search has happened before the link drops. The
lead falls below $+0.040$ only when an early start is combined with a long
duration. Table~\ref{tab:c2_overlap} shows the mechanism. Cell overlap
between robots rises under outage, but \questMR{}'s overlap at the longest
outage ($0.511$) is still below \bcPath{}'s clean overlap ($0.535$).

\begin{table}[h]
\centering
\small
\setlength{\tabcolsep}{6pt}
\begin{tabular}{@{}lccc@{}}
\toprule
Method & Clean & Outage $\le25\%$ & Outage $\le50\%$ \\
\midrule
Random & $0.519\pm0.008$ & $0.514\pm0.009$ & $0.515\pm0.010$ \\
\bcGreedy{} & $0.541\pm0.010$ & $0.528\pm0.010$ & $0.528\pm0.010$ \\
\bcPath{} & $0.535\pm0.009$ & $0.542\pm0.010$ & $0.567\pm0.011$ \\
\textbf{\questMR{}} & $\mathbf{0.459\pm0.010}$ & $\mathbf{0.490\pm0.009}$ & $\mathbf{0.511\pm0.010}$ \\
\bottomrule
\end{tabular}
\vspace{1mm}
\caption{\textbf{Under the longest outage, \questMR{} still overlaps less
than \bcPath{} does with full communication.} Cell overlap between robots
(lower is better); four UGVs, $50$ episodes. F-scores for the same runs are
in Table~\ref{tab:robustness}.}
\vspace{-5mm}
\label{tab:c2_overlap}
\end{table}

\subsection{Robot failure in heterogeneous teams}
\label{appx:c3_hetero}

\begin{figure}[h]
  \centering
  \includegraphics[width=0.6\linewidth]{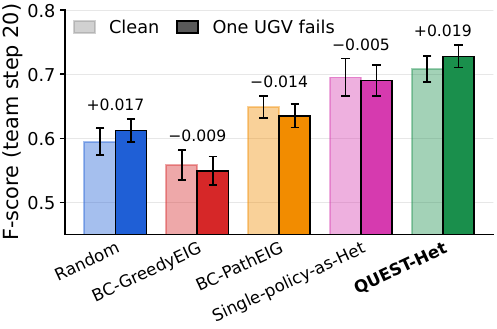}
  \caption{\textbf{One UGV fails in a two-UGV--one-UAV team.} F-score at
  team decision step $20$, clean and with failure ($25$ episodes, $\pm1$
  s.e.).}
  \label{fig:c3_hetero}
\end{figure}

We evaluate two-UGV--one-UAV teams ($B_{\mathrm{UGV}}=500$,
$B_{\mathrm{UAV}}=1000$, $25$ episodes) with and without the failure of
one UGV. We report F-score at team decision step $20$, while the budget
still binds. \questHet{} is the only learned policy whose F-score does not fall
(Fig.~\ref{fig:c3_hetero}), and Table~\ref{tab:c3_diagnostics} shows how
its behavior changes: the UAV shifts from wide to narrow footprints and
the surviving robots take longer routes per decision. \bcPath{}'s footprint
mix changes by at most $1.3$ percentage points.

\input{tables/tab_c3_diagnostics}

\subsection{Sensitivity to discount and reward coefficients}
\label{appx:ablations_extended}

Table~\ref{tab:sensitivity} summarizes the sweeps we ran while tuning. Each
entry is a single training run per value, judged by training curves and
evaluation on the training map, so these are tuning observations, not
estimates of seed-level sensitivity.

\begin{table}[h]
\centering
\small
\setlength{\tabcolsep}{4pt}
\begin{tabular}{@{}>{\raggedright\arraybackslash}p{0.21\linewidth}>{\raggedright\arraybackslash}p{0.25\linewidth}>{\raggedright\arraybackslash}p{0.47\linewidth}@{}}
\toprule
Parameter & Values (setting) & Observation \\
\midrule
Discount $\gamma$ & $0.90,\mathbf{0.95},0.97,0.99$ (all three) & Single UGV insensitive for $\gamma\ge0.9$. Teams prefer $0.95$; $0.97$ is within noise for UGV teams and slightly worse for heterogeneous teams; $0.99$ gives collapse-prone heterogeneous training. \\
Completion exponent $\alpha$ & $1,\mathbf{2},3$ & $\alpha=1$ settles just above the threshold $u^\star$; $\alpha=3$ is too steep when resolution stalls below it. \\
UGV step cost $c_\ell$ & $0.005,\mathbf{0.01},0.02,0.04$ (heterogeneous) & The UGV wanders far from UAV-flagged regions at $0.005$ and barely moves at $0.04$. \\
\bottomrule
\end{tabular}
\vspace{1mm}
\caption{\textbf{Tuning sweeps.} One training run per value; bold marks
the value used.}
\vspace{-5mm}
\label{tab:sensitivity}
\end{table}

\section{Compute and broader impact}
\label{appx:repro}

\subsection{Compute}
\label{appx:efficiency}

Each training run used one GPU (NVIDIA RTX A6000, $48$\,GB; some sweep runs
used an H100) and fits in $24$\,GB under bf16 mixed precision; the largest
tensor is the dense distance matrix used to build the message-passing
graph. A training run took about
$24$--$36$ hours for a single UGV, $36$--$48$ hours for UGV teams, and
$60$--$72$ hours for heterogeneous teams. The heterogeneous simulator is slowest, because every event advances
several platforms and rebuilds the claim map. BC training takes $30$--$90$ minutes. Including exploratory
runs and sweeps, training used about $4{,}500$ GPU-hours and evaluation
about $200$ GPU-hours, most of it for the Monte Carlo planners.

\paragraph{Scaling.}
The current implementation builds $\Gmp$ from a dense $O(|\Scal|^2)$
distance matrix before thresholding it. The retained graph is local
(radius $9$, at most $181$ neighbors), so it can be built directly in
$O(|\Scal|r^2)$ time and memory, and attention then scales with the number
of edges. Much larger areas would call for hierarchical or local
subgraphs.

\subsection{Broader impact}
\label{appx:impact}

Better coordination of search teams can shorten search-and-rescue
operations and reduce the cost of environmental monitoring and hazard
detection. The same capability could support surveillance of people. Our
work addresses mission-level decision making in simulation. Any
deployment would need the safety, privacy, and legal oversight appropriate
to the application.

%% file: tables/tab_env_summary.tex
\begin{table}[t]
\centering
\small
\setlength{\tabcolsep}{3.5pt}
\begin{tabular}{@{}lcccc@{}}
\toprule
& Single UGV & Single UAV & UGV team & UAV--UGV team \\
\midrule
Grid & $30\times30$ & $32\times32$ & $30\times30$ & $32\times32$ \\
Sensor noise $\sigma$ & $0.05/0.20/0.45$ & $0.15/0.25/0.35$ & $0.05/0.20/0.45$ & both \\
Footprint & range $\le3$ & tiles $2/4/8$ & range $\le3$ & both \\
Speed (cells per tick) & $1$ & $3$ & $1$ & $1$ / $3$ \\
Decision cap $T$ & $35$ & $60$ & $35$ (team) & $80$ (team) \\
Path budget $B$ & $600$ & $1200$ & $600$ (team) & $400$ (UGVs), $1200$ (UAVs) \\
Team size & --- & --- & $M\in\{2,3,4\}$ & $(U,V)\in\{1,2\}^2$ \\
Termination (settled) & all cells & all cells & $95\%$ of cells & $95\%$ of cells \\
\midrule
Efficiency coefficient $\eta$ & $2$ & $4$ & $4$ (team term) & $4$ (team term) \\
Step cost $c_\ell$ & $0.02$ & $0.01$ & $0.02$ & $0.01$ (UGV), $0.02$ (UAV) \\
Zero-length action reward & $-1$ & $-1$ & $0$ & $0$ \\
Completion bonus $R_0$ & $50$ & $80$ & $50$ & $80$ \\
Resolved margin $m$ & $0.1$ & $0.15$ & $0.1$ & $0.1$ \\
Collision factor (UGVs) & --- & --- & $0.5$ & $0.5$ \\
\bottomrule
\end{tabular}
\vspace{1mm}
\caption{\textbf{Training environments.} All settings train on
\texttt{maze} with object density $\rho=0.1$, multiply $T$ and $B$ by
independent factors from $\mathrm{Unif}(0.7,1.3)$ in each episode, and use
$\gamma=0.95$, $u^\star=0.5$, and $\alpha=2$ (Eq.~\ref{eq:completion_general}). Evaluation settings are in
Table~\ref{tab:protocol}. The single UAV is used only inside \spHet{}.}
\vspace{-5mm}
\label{tab:env_summary}
\end{table}

%% file: tables/tab_hyperparams.tex
\begin{table}[t]
\centering
\small
\begin{tabular}{@{}ll@{}}
\toprule
Hyperparameter & Value \\
\midrule
\multicolumn{2}{@{}l}{\emph{Network}} \\
Graph attention layers / heads / width & $4$ / $8$ / $64$ \\
Normalization / activation & LayerNorm / ReLU \\
Neighborhood threshold on $1/(d_M+1)$ & $0.10$ (UGV-only policies), $0.125$ (with UAVs) \\
Remaining-budget normalizers ($\bar B$, $\bar T$) & $1000$, $100$ \\
\midrule
\multicolumn{2}{@{}l}{\emph{Optimization}} \\
Target & clipped double-Q with Double-DQN selection (Eq.~\ref{eq:target}) \\
Discount $\gamma$ (per decision) & $0.95$ \\
Optimizer / learning rate / mini-batch & Adam / $3\times10^{-4}$ / $12$ \\
Loss / gradient clipping / precision & squared error / norm $10$ / bf16 mixed \\
Target update & Polyak, rate $0.005$ \\
\midrule
\multicolumn{2}{@{}l}{\emph{Data collection}} \\
Workers / replay capacity & $16$ / $10^6$ transitions \\
Update schedule & $214$ gradient steps per $256$ new transitions \\
Exploration & $\epsilon$: $1.0\to0.1$ over $50$K transitions ($80$K with UAVs) \\
Training length (transitions) & $86{,}287$ (one UGV), $64{,}160$ (UGV team), $68{,}419$ (UAV--UGV) \\
Checkpoint & best validated (single robot); final (teams) \\
Validation & every $4{,}096$ transitions, $50$ episodes on the training map \\
\midrule
\multicolumn{2}{@{}l}{\emph{Behavior cloning}} \\
Data & $50$K--$250$K expert state--action pairs on the \site{} map \\
Loss / stopping & cross-entropy / early stopping on a $20\%$ validation split \\
\bottomrule
\end{tabular}
\vspace{1mm}
\caption{\textbf{Hyperparameters.} Reward coefficients are in
Table~\ref{tab:env_summary}. A transition is one completed decision of one
robot.}
\vspace{-5mm}
\label{tab:hyperparams}
\end{table}

%% file: tables/tab_c4_grid_pl500.tex
\begin{table}[h]
\centering
\footnotesize
\setlength{\tabcolsep}{3pt}
\begin{tabular}{@{}lcccccccccccccccc@{}}
\toprule
UGVs $U$ & 1 & 1 & 1 & 1 & 2 & 2 & 2 & 2 & 3 & 3 & 3 & 3 & 4 & 4 & 4 & 4 \\
UAVs $V$ & 1 & 2 & 3 & 4 & 1 & 2 & 3 & 4 & 1 & 2 & 3 & 4 & 1 & 2 & 3 & 4 \\
\midrule
Random & .61 & .53 & \textbf{.53} & .48 & .63 & .57 & \textbf{.58} & .54 & .69 & .63 & .60 & \textbf{.59} & .71 & .68 & .63 & .59 \\
\bcGreedy{} & .59 & .51 & .49 & \textbf{.49} & .65 & .59 & .54 & \textbf{.54} & .67 & .62 & .60 & .53 & .68 & .64 & .61 & .57 \\
\bcPath{} & \textbf{.64} & .52 & .51 & .48 & .69 & .62 & .53 & .52 & .74 & .65 & .60 & .58 & .76 & \textbf{.70} & \textbf{.66} & .60 \\
\spHet{} & .64 & \textbf{.54} & .50 & .44 & .69 & .56 & .53 & .52 & .68 & .61 & .57 & .55 & .63 & .55 & .54 & .52 \\
\questHet{} & .63 & .54 & .49 & .45 & \textbf{.74} & \textbf{.62} & .56 & .52 & \textbf{.77} & \textbf{.68} & \textbf{.62} & .57 & \textbf{.77} & .68 & .65 & \textbf{.64} \\
\bottomrule
\end{tabular}
\vspace{1mm}
\caption{\textbf{Heterogeneous grid at team path length 500.} Mean F-score over $25$ episodes per composition $(U,V)$ ($U$ UGVs, $V$ UAVs). Best per column in bold. \questHet{} was trained on $U,V\in\{1,2\}$.}
\vspace{-5mm}
\label{tab:c4_grid_pl500}
\end{table}

%% file: tables/tab_c4_grid_endpoint.tex
\begin{table}[h]
\centering
\footnotesize
\setlength{\tabcolsep}{3pt}
\begin{tabular}{@{}lcccccccccccccccc@{}}
\toprule
UGVs $U$ & 1 & 1 & 1 & 1 & 2 & 2 & 2 & 2 & 3 & 3 & 3 & 3 & 4 & 4 & 4 & 4 \\
UAVs $V$ & 1 & 2 & 3 & 4 & 1 & 2 & 3 & 4 & 1 & 2 & 3 & 4 & 1 & 2 & 3 & 4 \\
\midrule
Random & .77 & .70 & .71 & .65 & .78 & .78 & .76 & .74 & .76 & .79 & .77 & .75 & .75 & .80 & .79 & .78 \\
\bcGreedy{} & .86 & .77 & .73 & .66 & .82 & .83 & .74 & .76 & .79 & .80 & .81 & .77 & .78 & .82 & .83 & .82 \\
\bcPath{} & \textbf{.90} & \textbf{.82} & \textbf{.78} & \textbf{.74} & \textbf{.91} & \textbf{.88} & \textbf{.86} & \textbf{.81} & .88 & \textbf{.88} & \textbf{.86} & \textbf{.82} & .84 & \textbf{.88} & \textbf{.87} & \textbf{.88} \\
\spHet{} & .84 & .61 & .58 & .55 & .83 & .71 & .66 & .59 & .81 & .79 & .71 & .64 & .68 & .63 & .66 & .66 \\
\questHet{} & .89 & .75 & .73 & .69 & .86 & .81 & .80 & .77 & \textbf{.89} & .78 & .76 & .76 & \textbf{.86} & .81 & .76 & .82 \\
\bottomrule
\end{tabular}
\vspace{1mm}
\caption{\textbf{Heterogeneous grid at the end of the budget.} Mean F-score over $25$ episodes per composition $(U,V)$. Best per column in bold.}
\vspace{-5mm}
\label{tab:c4_grid_endpoint}
\end{table}

%% file: tables/tab_c3_diagnostics.tex
\begin{table}[h]
\centering
\small
\setlength{\tabcolsep}{6pt}
\begin{tabular}{@{}lcc@{}}
\toprule
Diagnostic & \questHet{}: clean $\to$ failure & \bcPath{}: clean $\to$ failure \\
\midrule
UAV actions at widest footprint & $38.9\%\to28.9\%$ ($-10.0$) & $19.0\%\to20.4\%$ ($+1.3$) \\
UAV actions at narrowest footprint & $60.9\%\to70.9\%$ ($+10.0$) & $71.0\%\to69.9\%$ ($-1.1$) \\
Path per decision (cells) & $12.8\to15.2$ ($+2.5$) & $18.5\to17.4$ ($-1.1$) \\
\bottomrule
\end{tabular}
\vspace{1mm}
\caption{\textbf{Behavior after one UGV fails} (two-UGV--one-UAV team,
$25$ episodes). Changes in parentheses; footprint changes are in
percentage points.}
\vspace{-5mm}
\label{tab:c3_diagnostics}
\end{table}